\documentclass{article}
\usepackage{iclr2026_conference,times}

\usepackage[utf8]{inputenc}
\usepackage[T1]{fontenc}
\usepackage{hyperref}
\usepackage{url}
\usepackage{booktabs}
\usepackage{graphicx}
\graphicspath{{./}{iclr2026/}}
\usepackage{subcaption}
\usepackage{microtype}

\usepackage{multirow}
\usepackage{makecell}

\usepackage{tabularx}
\usepackage[table]{xcolor}

\title{SpaCE-Eval: A Benchmark for Real-World Multi-Modal Reasoning}

\author{
Xuyou Yang$^{1}$,
Yucheng Zhao$^{2}$,
Wenxuan Zhang$^{1}$\textsuperscript{*}, Immanuel Koh$^{1}$ \\
\\
$^{1}$Singapore University of Technology and Design \\
$^{2}$Alibaba Group \\
\\
\texttt{xuyou\_yang@mymail.sutd.edu.sg}\\
\texttt{yucheng.zhao@alibaba-inc.com}\\
\texttt{\{wxzhang, immanuel\_koh\}@sutd.edu.sg}\\
}

\footnotetext[1]{Corresponding author.}

\iclrfinalcopy 
\begin{document}

\maketitle

\begin{abstract}
Multi-modal Large Language Models (MLLMs) represent a significant advancement in artificial intelligence. Among the growing capabilities exhibited by MLLMs, abilities to understand and reason in real-world environments stand out as particularly vital as a fundamental prerequisite for a wide array of real-world applications. The current methods for evaluating MLLMs often fall short in their ability to comprehensively assess these crucial capabilities. However, being able to reason on complex environment-scale spaces, for example, room spaces, building spaces, and even urban spaces, and to predict the future and plan actions, is essential for humans and various autonomous agents to survive in the real physical world. To address these gaps, we propose a visual-question-answering benchmark, SpaCE-Eval (\textbf{Spa}tial Reasoning, \textbf{C}ommonsense Knowledge and \textbf{E}nvironment Interaction), designed to evaluate MLLM's reasoning abilities in real-world environments. As the name suggests, it challenges the models to reason on complex spatial scenarios, invoke commonsense knowledge of the physical world, and interact with the environment. The dataset consists of all new diagrams purposefully produced by humans, where diagram-question pairs are meticulously refined and selected through a rigorous pipeline. Additionally, with the benchmark, we evaluate a selection of leading MLLMs, both proprietary and open source. The results suggest that significant enhancement of MLLMs in reasoning in the real physical world is necessary to realise more advanced general artificial intelligence.
Code and dataset available at~\url{https://github.com/xuyou-yang/SpaCE-Eval}. 
\end{abstract}

\section{Introduction}
\label{intro}
Multi-modal Large Language Models (MLLMs) have advanced rapidly in recent years, showing growing capabilities in tasks that require joint visual and textual comprehension. Existing models, either commercial models such as GPT-4o~\citep{hurst2024gpt}, Grok~\citep{grok1212} and Gemini~\citep{team2023gemini}, or open-source ones such as Qwen2.5-VL~\citep{bai2025qwen2}, Llama 4~\citep{llama4_meta} and LLaVA-OneVision~\citep{li2024llava}, have achieved impressive performance on diverse visual question answering (VQA) tasks~\citep{goyal2017making,masry2022chartqa,singh2019towards,mathew2021docvqa,lu2023mathvista}. 

As MLLMs are increasingly deployed in real-world applications, including robotics~\citep{driess2023palm,li2024manipllm, yue2024deer}, autonomous navigation~\citep{shah2023vint,zhou2024navgpt}, and embodied agents~\citep{szot2024multimodal}, it becomes critical to assess \textbf{whether these models can reason effectively in dynamic physical environments}, which require spatial awareness, commonsense understanding, and interaction with the environment.

\begin{figure}[h]
    \centering
    \includegraphics[width=1\linewidth]{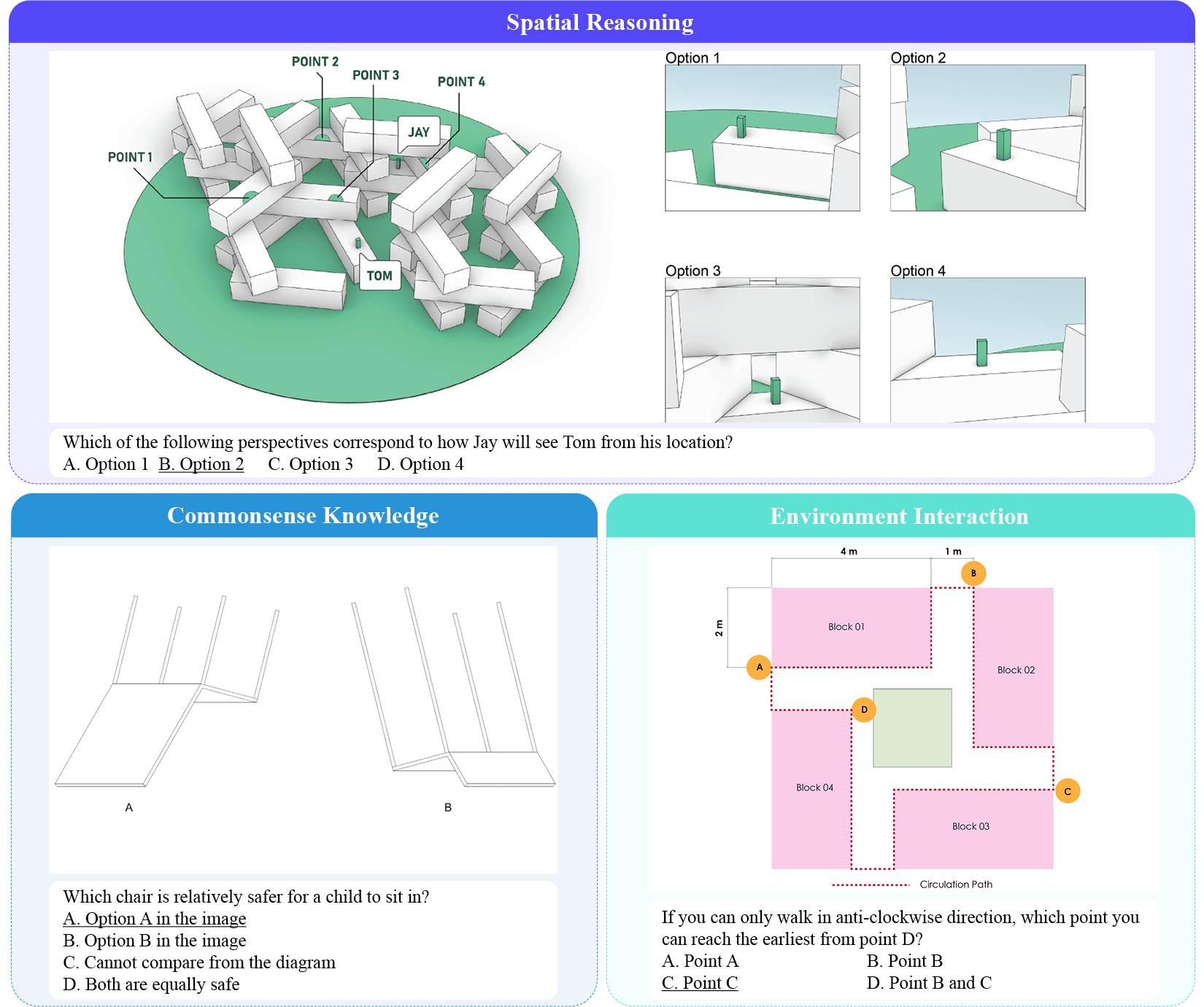}
    \caption{VQA examples of the three categories in SpaCE-Eval. The ground truth is indicated with \underline{underline}. }
    \label{fig:overview}
    \vspace{-0.5cm}
\end{figure}

A number of benchmarks have been proposed to evaluate MLLMs’ visual reasoning abilities, but existing efforts fall short in several important aspects.
First, existing spatial understanding and reasoning datasets~\citep{wang2024picture,chen2024spatialvlm,liu2023visual,cheng2024spatialrgpt} often focus on object scale understanding (e.g., household objects, table games), ignoring that the environment we live in has much more diverse scales, ranging from a room, a building, to a community and even a city. More importantly, the tasks are typically simple, such as object counting, position understanding, and relative relationships (e.g., left or right, close or far etc.), whereas spatial relationships are more complicated in the real world, and require different types of reasoning abilities.
Second, while some datasets probe physical or social commonsense, for example, PIQA~\citep{bisk2020piqa}, VisualCOMET~\citep{park2020visualcomet} and CulturalVQA~\citep{nayak2024benchmarking}, they typically lack spatial grounding, making it difficult to evaluate how well MLLMs integrate such knowledge with physical context.
Third, most existing datasets assess a static understanding of a given image, instead of reasoning about options or actions to interact with the environment.
However, predicting and planning for what will happen next is essential for humans and autonomous agents to interact with complex environments to survive. 

To address these limitations, we introduce \textbf{SpaCE-Eval} (\textbf{Spa}tial Reasoning, \textbf{C}ommonsense Knowledge and \textbf{E}nvironment Interaction), a new benchmark designed to evaluate MLLM’s capability to reason in real-world environments. As shown in Figure~\ref{fig:overview}, SpaCE-Eval consists of three categories: (1) \textbf{Spatial Reasoning} assesses models’ spatial reasoning abilities in environments on multiple scales. It requires the MLLMs to comprehensively reason on spaces which have complex spatial configurations and relationships in real-world scenarios.; (2) \textbf{Commonsense Knowledge} tests the MLLM's background knowledge necessary to conduct reasoning in the real-world spaces at the commonsense level.   (2) \textbf{Environment Interaction} evaluates MLLMs’ ability to compare options, make decisions and predict affordances in real-world conditions, as a user or a decision maker, in order to better interact with the environment. The scale of spaces and reasoning subjects utilised in all categories ranges from small items, rooms, buildings, to urban contexts. Together, these three categories target core competencies required to deploy MLLMs in a real physical world.

To construct SpaCE-Eval, we employ a rigorous pipeline. First, human experts with design backgrounds draw brand-new diagrams for every task category. Different from statistical charts, these new diagrams are info-graphics. This approach offers two key benefits: (i) all diagrams are freshly created, eliminating data-contamination risks and preventing models from relying on prior exposure to publicly available diagrams; and (ii) by encouraging contributors to follow professional standards while retaining their personal drawing styles, we achieve greater visual diversity.
Next, two carefully crafted questions are written for every diagram, each with text or visual answer choices. 
Each item then undergoes a three-stage quality process: peer review for clarity and correctness, adversarial rewriting to remove linguistic shortcuts, and multiple rounds of verification by expert meta-annotators.
The final release contains 1,139 high-quality image-question pairs across the benchmark’s three main categories.

Based on the newly introduced SpaCE-Eval benchmark, we evaluate a wide range of proprietary and open-source MLLMs, covering different model families and sizes. SpaCE-Eval appears to be very challenging across all sorts of models, especially with the Spatial Reasoning category. For instance, the best overall result is only 56.37\% across all tested models, while the highest accuracy in Spatial Reasoning is merely 42.25\% both achieved by GPT-5~\citep{gpt5}.
We also observe that models perform significantly worse as the spatial scale increases, and visual understanding consistently lags behind textual comprehension. Moreover, analysis reveals that many models rely heavily on surface-level patterns rather than engaging with deeper conceptual or spatial structures.
These findings underscore the need for improved multi-modal reasoning capabilities and highlight SpaCE-Eval as a robust benchmark for measuring progress in real-world MLLM reasoning.

\section{Related Work}
\label{RelatedWork}

\paragraph{MLLMs} The remarkable progress of large language models (LLMs) has driven widespread adoption of the Transformer architecture~\citep{vaswani2017attention} in the computer vision domain, leading to the development of models like ViT~\citep{dosovitskiy2020image}, CLIP~\citep{radford2021learning}, and MAE~\citep{he2022masked}. Leveraging the foundational capabilities of LLMs, MLLMs such as GPT-4o~\citep{hurst2024gpt}, Qwen2.5-VL~\citep{bai2025qwen2}, LLaVa~\citep{liu2023visual} integrate information across multiple modalities and have shown strong generalisation across a wide array of tasks. In particular, these models have demonstrated increasingly sophisticated reasoning capabilities in real-world environments, where understanding spatial relationships and physical constraints is critical. In addition to excelling at tasks like different sorts of VQA~\citep{yue2024mmmu, singh2019towards,mathew2021docvqa,masry2022chartqa} and mathematical reasoning~\citep{lu2023mathvista}, these models show growing competence in spatial~\citep{cheng2024spatialrgpt, chen2024spatialvlm} and commonsense~\citep{park2020visualcomet, nayak2024benchmarking} reasoning, marking a significant step toward grounded intelligence in complex physical contexts.

\begin{table}[b]
\caption{Comparison of representative benchmarks in three categories.}
\label{tab:benchmark_comparison}
\scriptsize 
\centering
\renewcommand{\arraystretch}{1}
\begin{tabularx}{1\linewidth}{lXXX}
\toprule
\textbf{Benchmark} & \textbf{Spatial Reasoning} & \textbf{Commonsense Knowledge} & \textbf{Environment Interaction} \\
\midrule
Spatial VQA~\mbox{\citep{chen2024spatialvlm}} & Simple relative location, distance, height, etc. & -- & -- \\
\noalign{\hrule height 0.1pt}
SpatialEval~\mbox{\citep{wang2024picture}} & Spatial map, maze, grid, etc.
 & -- & -- \\
\noalign{\hrule height 0.1pt}
GRASP~\mbox{\citep{jassim2023grasp}} & -- & Object grounding and intuitive physics & -- \\
\noalign{\hrule height 0.1pt}
CulturalVQA~\mbox{\citep{nayak2024benchmarking}} & -- & Geo-diverse cultural understanding & -- \\
\noalign{\hrule height 0.1pt}
VisualCOMET~\mbox{\citep{park2020visualcomet}} & -- & Visual commonsense & Events before and after, human intent \\
\noalign{\hrule height 0.1pt}
CLEVRER~\mbox{\citep{yi2019clevrer}} & Object trajectories, relative positions & Physical commonsense (e.g., collisions, feasibility) & -- \\
\noalign{\hrule height 0.1pt}
\rowcolor{gray!10}
\textbf{Ours} & \textbf{Complex spatial relations of multiple spatial scales} & 
\textbf{Intuitive science, engineering, physics, and culture} & 
\textbf{Interaction with environment} \\
\bottomrule
\end{tabularx}
\end{table}

\paragraph{Benchmarks}Our work is mostly related to benchmarks and datasets that cover one or more aspects of the three categories in SpaCE-Eval. We compare some representative benchmarks related to our work in Table~\ref{tab:benchmark_comparison}. Firstly, existing benchmarks on spatial reasoning~\citep{wang2024picture,chen2024spatialvlm,liu2023visual,cheng2024spatialrgpt} focus on relative spatial relationships between objects, such as relative position, adjacency and orientation. Benchmarks like SptialEval~\citep{wang2024picture} test models’ ability to perform in table games, for example, navigate in mazes. Despite the challenging spatial reasoning process, these are not the real physical world. Secondly, benchmarks~\citep{jassim2023grasp,meng2024towards} that assess the commonsense knowledge of the models mainly concentrate on understanding physical features and laws, and do not contain cultural context~\citep{nayak2024benchmarking} that is also an important aspect of the real world. Lastly, datasets ~\citep{shridhar2020alfred,padmakumar2022teach,fan2022minedojo} on interaction in various environments are mostly used to evaluate or enhance embodied agents given instructions. In addition to these single-category benchmarks, some benchmarks~\citep{park2020visualcomet,yi2019clevrer} cover two areas of the three. 

\section{The SpaCE-Eval Benchmark} 
\label{TheBenchmark}

We introduce the SpaCE-Eval, a novel and meticulously curated benchmark to assess the reasoning abilities of MLLMs in real physical world environments. The benchmark challenges the abilities of MLLMs to perform complex reasoning on multiple scales of spaces. It provides questions which require the integration of abstract visual perception, spatial simulation, commonsense knowledge and deliberate reasoning abilities to answer. These abilities are essential for humans and autonomous agents to navigate and survive in real physical world. 

\begin{figure}[h]
    \centering
    \includegraphics[width=1\linewidth]{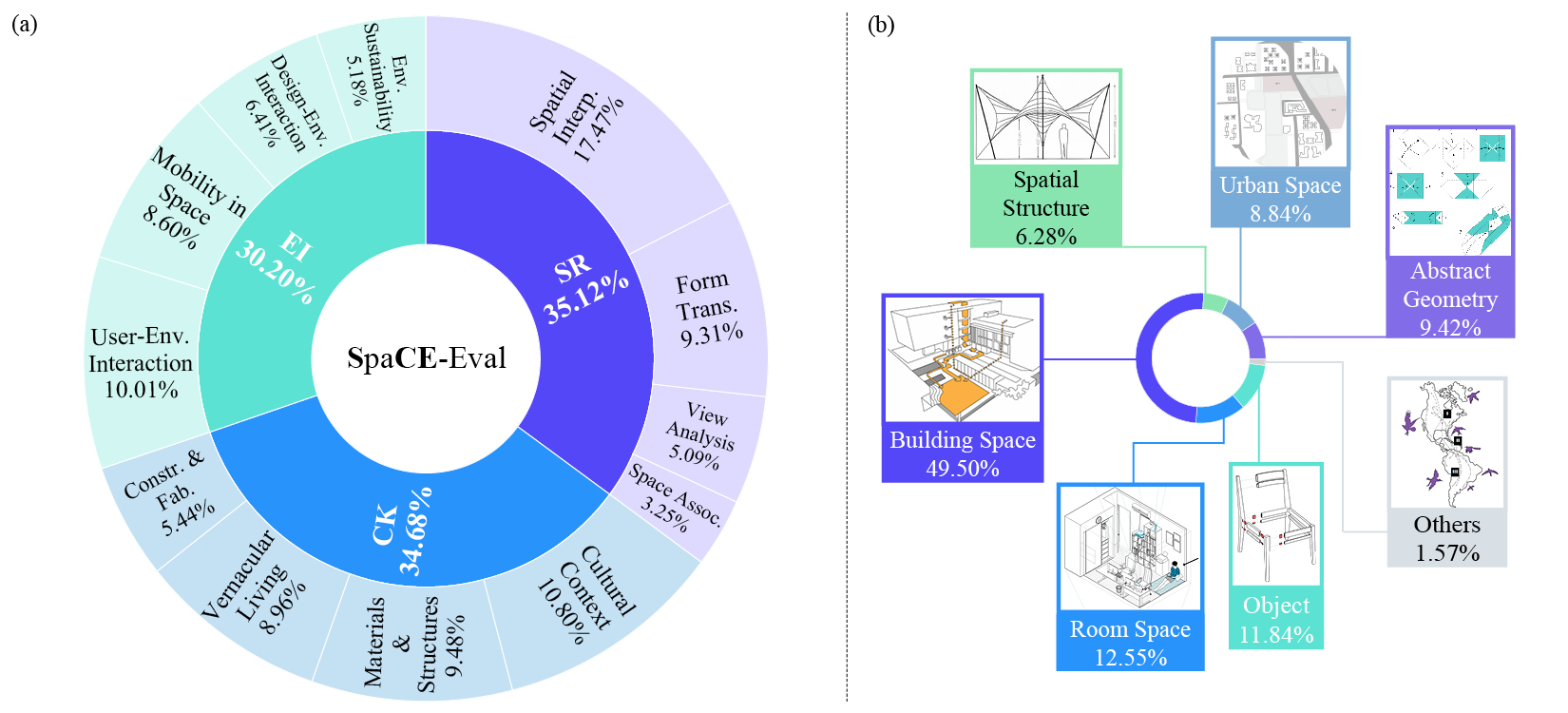}
    \caption{Overview of the dataset. (a) The dataset comprises three main categories: Spatial Reasoning (SR), Commonsense Knowledge (CK), Environment Interaction (EI), and twelve subcategories, with each category assigned a corresponding data ratio. (b) The benchmark challenges models to reason on a wild range of spatial scales.} 
    \label{fig:composition}
\end{figure}

\subsection{Dataset Design}

Considering the abilities and background knowledge required to understand and reason in the real world, we design three parallel main categories of the dataset: Spatial Reasoning, Commonsense Knowledge and Environment Interaction. To obtain more detailed insights, there are also four subcategories within each main category. Figure~\ref{fig:composition} illustrates the composition of the dataset. Appendix~\ref{App_DataDetail} displays examples of each category and subcategory.

\paragraph{Spatial Reasoning}
This category assesses models’ fundamental spatial reasoning abilities in real world spaces with complex spatial relationships and of various scales, from rooms, buildings, to urban contexts. It requires the MLLMs to comprehensively interpret spaces through various complicated spatial reasoning process, including (i) Spatial Interpretation: reasoning one correct perspective/view from a given angle or viewpoint, including indoor and outdoor, static and dynamic conditions; (ii) Space Association: associating spaces by linking different views (plan, section, or elevation); (iii) View Analysis: analysing visibility of items or spaces in complex spatial setups; and (iv) Form Transformation: predicting the new form under explicitly or implicitly given transformation rules.

\paragraph{Commonsense Knowledge}
This category tests the MLLMs' background knowledge associated with spaces necessary to conduct reasoning in the real world at the commonsense or intuitive level. It consists of a wide range of fields categorised into four groups: (i) Material and Science: assessing intuitive understanding of material science and structural stability; (ii) Construction and Fabrication: evaluating logic of construction or fabrication of objects (e.g. joints, furniture) and small to large spatial structures; (iii) Vernacular Living: examining the knowledge of unique living style of local societies; and  (iv) Cultural Context: testing model's understanding of regional, historic, and religious cultural representation.

\paragraph{Environment Interaction}
The environment interaction category evaluates MLLMs’ ability to compare options, make decisions and predict affordances in real-world environments, as a user or a decision maker of different spaces.  User-Environment Interaction asks questions such as how to choose spaces under different weather conditions from a space user’s perspective. Design-Environment Interaction asks questions from a space decision maker’s view, for example, how to set up a space to achieve desired goals. Mobility in Space challenges the models to select or plan the navigation in various environments through different means of transportation or for different subjects (e.g. humans, vehicles, other animals). Finally, Environment Sustainability tests the understanding of models of environmental sustainability strategies and systems in the real world. 

\subsection{Dataset Construction}

\paragraph{Data curation}
The dataset collection consists of two steps. First, 51 university students representing multiple nationalities, cultural backgrounds and design traditions are asked to produce brand new diagrams for every subcategory. Students with design (mostly architecture-related) backgrounds are intentionally chosen because they are trained to possess strong spatial abilities, including the ability to create high-quality visual representations of the physical world from scratch. This approach yields two key benefits: (i) all diagrams are freshly created, eliminating data-contamination risks and preventing models from relying on prior exposure to publicly available diagrams; and (ii) by encouraging contributors to follow professional standards while retaining their personal drawing styles, we achieve greater visual diversity of the diagrams. Second, the contributors are asked to carefully craft two questions for every diagram, each with text or visual answer choices. Specific requirements are given to the contributors during the data generation process: (i) the diagrams must accurately represent information aligned with specific categories; (ii) the questions should be closely related to the diagram and the categories; (iii) reasoning process must be involved to answer the questions to avoid simple pattern match; (iv) linguistic or positional shortcuts should be avoided. 

\paragraph{Data format}
The type of question in the benchmark is visual question answering. All the questions are single-answer multiple-choice questions with four choices. However, while some questions have four text options, others have purely visual options, where question text contains only the labels of the visual options in the image. 
To mitigate the potential model bias on the answer’s locations and labels, the choices of all questions are randomly shuffled so that the probability of each position (A, B, C and D) being the correct answer is approximately evenly distributed (25.46\%, 25.37\%, 25.46\%, and 23.71\%, respectively). 

\begin{figure}[h]
    \centering
    \includegraphics[width=1\linewidth]{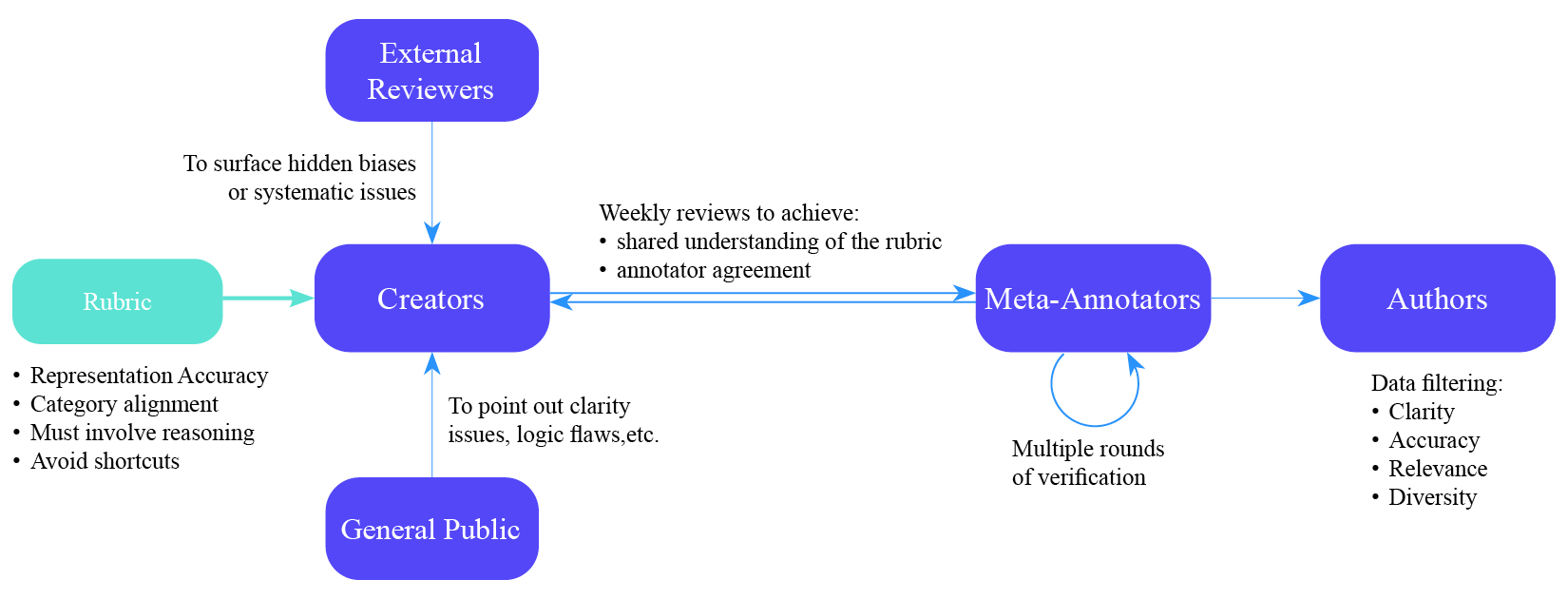}
    \caption{The pipeline of data quality control.} 
    \label{fig:quality}
\end{figure}

\paragraph{Data quality control}
To further control the quality of the dataset, all 742 diagrams and 1484 questions produced then undergo a multi-stage refinement and screening process. Figure~\ref{fig:quality} illustrates the pipeline of data quality control. 

(i) During the data creation phase, contributors met weekly with the meta-annotators to review a subset of their diagram–question pairs. In these meetings, ambiguous cases were discussed in detail, and concrete examples were illustrated. This iterative feedback loop ensured that contributors gradually converged to a shared understanding of the rubric, leading to de facto annotator agreement over time rather than idiosyncratic interpretations by different students.

(ii) Volunteers from various backgrounds representing the general population are invited to review all image-question pairs and point out clarity issues, logic flaws, and any other errors for the contributors to refine the diagrams and texts accordingly.  

(iii) A few dedicated reviewing sessions were conducted with external reviewers who were not involved in the initial data creation. Their independent perspective helped to surface hidden biases or systematic issues that might not be obvious to the original creators, further increasing the soundness and robustness of the dataset. 

(iv) Multiple rounds of verification are conducted by meta-annotators. At this stage, 50 questions are adversarially rewritten to eliminate linguistic shortcuts where applicable. For example, options with features such as special length and sentiment that make them appear more likely to be the correct answer are modified. This involves a small proportion of questions. Each data entry is examined to ensure that referring to the visual input is necessary to answer the questions. During this process, 1468 questions remain unchanged.

(v) Finally, all the data is filtered again by the authors, where the key selection criteria include clarity, accuracy, relevance, and diversity of the image-question pairs. In this process, 41 diagrams and 345 questions are excluded. As a result, 701 diagrams and 1139 questions that meet all requirements are kept. 

\subsection{Data Analysis}

The dataset consists of 1139 image-question pairs in total, where Spatial Reasoning, Commonsense Knowledge and Environment Interaction contribute 400, 395 and 344 questions respectively. The proportion of each subcategories is displayed in Figure~\ref{fig:composition} (a).

In addition to the categories and subcategories, the dataset can be divided into nine groups according to the scale of space each question requires to be reasoned on, namely: object (e.g. furniture, columns, decorative tiles), room space (e.g. a bedroom, a hall, a unit/apartment), building space (an individual building or a building cluster, interior or exterior), spatial structure (e.g. a shell, a bridge, an arch), urban space (e.g. street blocks, road networks, a park, a waterfront, a village), abstract geometry and others. The distribution and example of each scale is illustrated in Figure~\ref{fig:composition} (b). 

To further enhance models’ visual reasoning capabilities and reduce reliance on purely linguistic cues, 40\% of the questions are provided with purely visual options. To correctly answer these questions, the models need to not only perceive visual information of the question but also interpret the visual descriptions of the options or simulate corresponding views. Figure~\ref{fig:overview} Spatial Reasoning part and Figure~\ref{fig:analysis} (b) demonstrate examples of questions with purely visual options. The rest 60\% of questions provide text options.  

To check the similarity of the diagrams to existing images, ~\cite{google_cloud_vision} Vision is deployed to search for similar images of each diagram. An average cosine similarity is calculated between the diagrams and their top most similar images found in the search using CLIP~\citep{radford2021learning} embeddings. The comparison reveals that 75\% of the diagrams achieve similarity scores under 0.723, with 50\% scoring below 0.665, and an overall mean of 0.654.

\section{Experiments}
\label{Experiments}

Based on the SpaCE-Eval benchmark, we conduct extensive evaluations on a selection of both proprietary and open-source MLLMs and analyse the results. 

\subsection{Models}

We consider a wide range of proprietary and competitive open-source MLLMs to perform a comprehensive evaluation on SpaCE-Eval. For proprietary models, we consider GPT-5~\citep{gpt5}, GPT-5-mini~\citep{gpt5}, GPT-4o~\citep{hurst2024gpt}, GPT-4o-mini~\citep{hurst2024gpt},GPT-o4-mini~\citep{hurst2024gpt}, grok-2-vision-1212~\citep{grok1212} (grok-2-vision), claude-3.7-sonnet~\citep{claude}, claude-sonnet-4~\citep{claude4} and gemini-2.5-flash-preview~\citep{team2023gemini} (gemini-2.5-flash). For open-source models, we evaluate the Llama-4~\citep{llama4_meta} family, including Llama-4-Maverick-17B-128E-Instruct (Llama-4-Maverick) and Llama-4-Scout-17B-16E-Instruct (Llama-4-Scout); the gemma-3~\citep{team2025gemma} family, including gemma-3-27b-it, gemma-3-12b-it and gemma-3-4b-it; the Qwen2.5-VL~\citep{bai2025qwen2} family, including Qwen2.5-VL-72B-Instruct (Qwen2.5-VL-72B) and Qwen2.5-VL-7B-Instruct (Qwen2.5-VL-7B); and other representative MLLMs including Pixtral-12B~\citep{agrawal2024pixtral}, glm-4.1v-9b-thinking~\citep{vteam2025glm45vglm41vthinkingversatilemultimodal} (glm-4.1v-9b), Idefics3-8B-Llama3~\citep{laurençon2024building}, llava-onevision-7b~\citep{li2024llava}, Phi-4-multimodal-instruct~\citep{abouelenin2025phi} (Phi-4-multimodal) and smolvlm-2b~\citep{marafioti2024smolvlm}.
In addition, human volunteers of various backgrounds are invited to manually solve the questions, through which average human performance (Human Avg.) is obtained.

We evaluate most models using the OpenRouter API~\citep{openrouter} for efficiency, for models that are not supported by OpenRouter, we deploy the models using VLLM~\citep{kwon2023efficient} and use their default hyperparameter for inference. The detailed prompt structure and model API or links are provided in Appendix~\ref{APP_exp_detail}. When the model prediction is not exactly the same expression as the ground truth (e.g. model prediction is not answer "A", but may have the same linguistic meaning as option A), we use GPT-4o-mini~\citep{hurst2024gpt} to classify whether the prediction is correct. 

\subsection{Main Results}

In this section, we present a comprehensive comparison of different MLLMs based on SpaCE-Eval, the details are shown in Table~\ref{tab_main_result}. For each model, the accuracy is represented by the percentage of correct predictions out of the total predictions in each category. We summarise our key finding as follows.

\begin{table}[h]
\caption{Evaluation results of various MLLMs on SpaCE-Eval. We evaluate the three main categories: Spatial Reasoning, Commonsense Knowledge and Environment Interaction. For each main category, we evaluate the four subcategories. SI, SA, VA and FT represent Spatial Interpretation, Space Association, View Analysis and Form Transformation, respectively. MaS, CF, CC and VL represent Materials and Structures, Construction and Fabrication, Cultural Context and Vernacular Living, respectively. UEI, DEI, MiS and ES represent User-Environment Interaction, Design-Environment Interaction, Mobility in Space and Environment Sustainability, respectively. \textbf{Bold} indicates the best performance of each category, while \underline{underlined} denote the second-best performance in each category.}
\label{tab_main_result}
\begin{center}
\renewcommand{\arraystretch}{1.5}
\resizebox{\textwidth}{!}{%
\setlength{\tabcolsep}{3pt}
\begin{tabular}{lcccccccccccccccc}
\toprule
\multirow{2}{*}{\textbf{Model Name}} & \multirow{2}{*}{\makecell{\textbf{Overall}\\\textbf{Mean}}} &
\multicolumn{5}{c}{\textbf{Spatial Reasoning}} &
\multicolumn{5}{c}{\textbf{Commonsense Knowledge}} &
\multicolumn{5}{c}{\textbf{Environment Interaction}} \\
\cmidrule(lr){3-7} \cmidrule(lr){8-12} \cmidrule(lr){13-17}
& & \textbf{SI} & \textbf{SA} & \textbf{VA} & \textbf{FT} & \textbf{Mean} & \textbf{MaS} & \textbf{CF} & \textbf{CC} & \textbf{VL} & \textbf{Mean} & \textbf{UEI} & \textbf{DEI} & \textbf{MiS} & \textbf{ES} & \textbf{Mean} \\
\midrule

Human Avg. & 79.00 & 84.92 & 89.19 & 92.24 & 76.24 & 84.18 & 81.48 & 65.32 & 58.2 & 81.86 & 71.83 & 72.64 & 80.82 & 91.84 & 80.17 & 81.34 \\
\midrule
\rowcolor{gray!10}
\multicolumn{17}{c}{\textbf{Proprietary MLLMs}} \\

GPT-5 & \textbf{56.37} & \textbf{39.70} & \textbf{45.95} & \textbf{46.55} & \textbf{43.4} & \textbf{42.25} & \underline{69.44} & \underline{61.29} & \textbf{62.60} & \textbf{69.61} & \textbf{66.08} & \textbf{65.79} & \textbf{60.27} & 50.0 & \underline{74.58} & \textbf{61.63} \\
GPT-5-mini & \underline{52.15} & \underline{33.67} & \textbf{45.95} & 39.66 & \underline{38.68} & \underline{37.00} & \textbf{70.37} & 58.06 & \underline{53.66} & 62.75 & \underline{61.27} & 58.77 & \underline{54.79} & \underline{53.06} & \textbf{76.27} & \underline{59.3} \\
GPT-4o-mini & 39.68 & 16.08 & 27.03 & 32.76 & 29.25 & 23.00 & 62.96 & 45.16 & 36.59 & 47.06 & 47.85 & 55.26 & 45.21 & 36.73 & 66.10 & 49.71 \\
GPT-o4-mini & 45.04 & 25.63 & 29.73 & 37.93 & 25.47 & 27.75 & 61.11 & 56.45 & 47.51 & 56.86 & 54.94 & 56.14 & 42.47 & 47.96 & 72.88 & 53.78 \\
grok-2-vision & 42.32 & 30.15 & 24.32 & 32.76 & 30.19 & 30.00 & 59.26 & 45.16 & 35.77 & 54.90 & 48.61 & 55.26 & 35.62 & 41.84 & 67.80 & 49.42 \\
claude-sonnet-4 & 48.64	& 29.65	& \underline{37.84}	& 41.38	& 28.30	& 31.75	& 64.81	& 53.23	& \underline{53.66}	& \underline{63.73}	& 59.24	& 57.89	& 49.32	& 50.00	& 71.19	& 56.10 \\
claude-3.7-sonnet & 47.41 & 26.63 & 16.22 & 41.38 & 33.96 & 29.75 & 65.74 & 53.23 & 46.34 & \underline{63.73} & 57.22 & 54.39 & 47.95 & \textbf{56.12} & 72.88 & 56.69 \\
gemini-2.5-flash & 47.50 & 25.13 & 24.32 & \underline{43.10} & 28.30 & 28.50 & 64.81 & \textbf{62.90} & 47.97 & 58.82 & 57.72 & \underline{61.40} & 49.32 & 51.02 & 72.88 & 57.85 \\
\midrule
\rowcolor{gray!10}
\multicolumn{17}{c}{\textbf{Open-source MLLMs}} \\
Qwen2.5-VL-72B & 37.84 & 19.10 & \underline{35.14} & 27.59 & 33.96 & 25.75 & 57.41 & 38.71 & 26.83 & \textbf{59.80} & 45.57 & 53.51 & 35.62 & 31.63 & 50.85 & 43.02 \\
gemma-3-27b-it & 39.77 & 23.12 & 21.62 & 39.66 & 21.70 & 25.00 & 57.41 & \textbf{58.06} & 32.52 & \underline{55.88} & 49.37 & 46.49 & \textbf{52.05} & 34.69 & 55.93 & 45.93 \\
Llama-4-Maverick & \textbf{45.92} & 22.11 & \textbf{37.84} & 37.93 & 29.25 & 27.75 & \textbf{67.59} & \textbf{58.06} & \textbf{47.97} & 49.02 & \textbf{55.19} & \textbf{57.89} & 49.32 & \textbf{44.90} & \textbf{81.36} & \textbf{56.40} \\
Llama-4-Scout & 39.42 & 18.09 & 21.62 & 34.48 & 29.25 & 23.75 & 56.48 & 48.39 & 36.59 & 46.08 & 46.33 & 52.63 & 42.47 & 41.84 & 66.10 & 49.71 \\
gemma-3-12b-it & 37.05 & 19.10 & 16.22 & 36.21 & 22.64 & 22.25 & 52.78 & 45.16 & 33.33 & 50.00 & 44.81 & 42.11 & 39.73 & 35.71 & 74.58 & 45.35 \\
Pixtral-12B-2409 & 39.77 & 25.13 & 27.03 & 37.93 & 33.96 & 29.50 & 50.93 & 45.16 & 34.96 & 48.04 & 44.30 & 49.12 & 39.73 & 30.61 & \underline{76.27} & 46.51 \\
glm-4.1v-9b & \underline{43.37}	& 24.12 & \textbf{37.84}	& 36.21	& 29.25	& 28.50	& 60.19	& 41.94	& \underline{47.97}	& 50.00	& 50.89	& 50.88	& \underline{50.68}	& \underline{42.86}	& 71.19	& \underline{52.03} \\
Idefics3-8B-Llama3 & 38.72 & 21.11 & 18.92 & \textbf{44.83} & \underline{34.91} & 28.00 & 56.48 & 41.94 & 35.77 & 49.02 & 45.82 & 54.39 & 35.62 & 29.59 & 52.54 & 43.02 \\
Qwen2.5-VL-7B & 37.14 & 19.60 & 21.62 & \underline{41.38} & 31.13 & 26.00 & 48.15 & 45.16 & 34.96 & 41.18 & 41.77 & 47.37 & 41.10 & 34.69 & 61.02 & 44.77 \\
llava-onevision-7b & 42.41 & 26.63 & \underline{35.14} & 37.93 & 33.96 & \textbf{31.00} & \underline{58.33} & \underline{56.45} & \underline{37.40} & 50.98 & \underline{49.62} & \underline{56.14} & 41.10 & 31.63 & 64.41 & 47.38 \\
Phi-4-multimodal & 38.72 & \underline{27.14} & 29.73 & 31.03 & \textbf{35.85} & \underline{30.25} & 49.07 & 30.65 & 36.59 & 41.18 & 40.25 & 45.61 & 47.95 & 37.76 & 62.71 & 46.80 \\
gemma-3-4b-it & 36.00 & 22.11 & 24.32 & 32.76 & 24.53 & 24.50 & 55.56 & 35.48 & 30.89 & 45.10 & 42.03 & 43.86 & 31.51 & 39.80 & 57.63 & 42.44 \\
smolvlm-2b & 36.00 & \textbf{28.14} & 32.43 & 27.59 & 33.96 & 30.00 & \underline{58.33} & 41.94 & 34.96 & 35.29 & 42.53 & 38.60 & 27.40 & 33.67 & 42.37 & 35.47 \\
\bottomrule
\end{tabular}%
}
\end{center}
\end{table}
\paragraph{Overall result}
SpaCE-Eval is a very challenging benchmark. The best result across all the tested models is only 56.37\% achieved by GPT-5~\citep{gpt5}, The proprietary models achieve an overall accuracy between 39.68\% and 56.37\%, and the majority of open-source models can only reach an overall accuracy of less than 40\%, except for Llama-4-Maverick~\citep{llama4_meta}, glm-4.1v-9b~\citep{vteam2025glm45vglm41vthinkingversatilemultimodal}and llava-onevision-7b~\citep{li2024llava}, whose accuracy is 45.92\%, 43.37\% and 42.41\% respectively. 

\paragraph{Cross-category result}
Trained on large-scale data, the models achieve as highest as 66.08\% and 61.63\% in the Commonsense Knowledge and Environment Interaction categories. However, their performance in the Spatial Reasoning is dramatically lower, with scores of only 42.25\%, with the majority of which only slightly higher than random guesses, highlighting a significant capability gap between Spatial Reasoning and the other two categories. 

\paragraph{Cross-model-scale result} 
According to the results, generally, the models with larger sizes perform better than those with smaller sizes. For example, in the Gemma~\citep{team2025gemma} series, the largest model (gemma-3-27b-it) has the best performance (39.77\%), the middle size version (gemma-3-12b-it) has the medium accuracy (37.05\%), and the smallest model (gemma-3-4b-it ) has the least accuracy (36.00\%). Similarly, Qwen2.5-VL-72B-Instruct~\citep{bai2025qwen2} has higher overall accuracy than Qwen2.5-VL-7B-Instruct. 

\paragraph{Human vs. model}
In contrast to model performances, the average human results in Table~\ref{tab_main_result} demonstrate a different pattern. Humans achieve the highest results in Spatial Reasoning and the second highest in Environmental Interaction. Both categories require stronger reasoning abilities than the Commonsense Knowledge category, especially for Spatial Reasoning. Noticeably, GPT-5~\citep{gpt5} has surpassed human average results in the Cultural Context subcategory, under Commonsense Knowledge. Despite such differences, human performance in spatial reasoning (84.18\%) and environment interaction (81.34\%) is significantly higher than all the models (at best 42.25\% and 61.63\% respectively). This result suggests that humans are comparatively stronger in reasoning than in memorisation, and maintain a clear advantage over current models in reasoning ability.

\begin{figure}[h]
    \centering
    \includegraphics[width=1\linewidth]{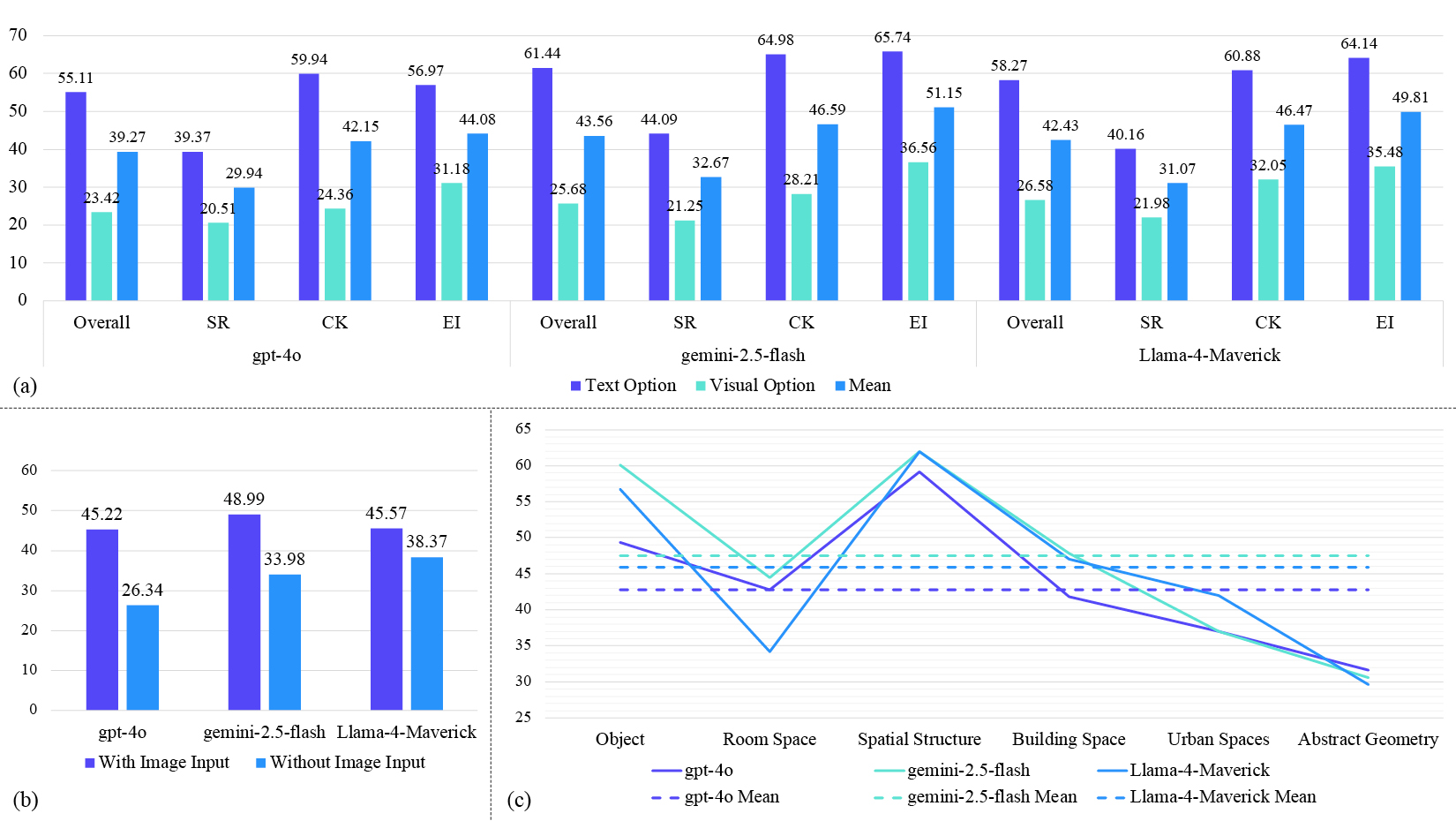}
    \caption{ (a) Model performances on questions with textual options and those with purely visual options. (b) Model performances on questions with and without image input. (c) Models' accuracy across different scales. The dashed lines indicate models' mean accuracy over all scales.}
    \label{fig:cross_scale_results}
\end{figure}

\paragraph{Visual vs. textual}
The evaluation reveals notable imbalance between textual and visual reasoning. Figure~\ref{fig:cross_scale_results}(a) compares model performance on questions with textual options and those with purely visual options. Consistently, throughout all categories, the models perform significantly lower in visual-only options compared to options with text. This disparity indicates that MLLMs possess substantially weaker capabilities in visual comprehension and reasoning compared to textual reasoning. Additionally, Figure~\ref{fig:cross_scale_results}(b) further compares performance with and without image input. When images are absent, model accuracy declines significantly, underscoring the strong dependency of MLLMs on visual inputs to answer questions in our benchmark.

\subsection{Analysis of Current Limitations}

A particularly prominent limitation revealed by the evaluation is the models’ incapacity to bridge spatial scales, especially when reasoning across local-to-global and global-to-local relations. This may stem from challenges in reasoning over larger spatial extents and in performing spatial simulation. In addition, the models exhibit difficulties in abstract interpretation and reasoning. We briefly analyse these failure patterns in this section. More in-depth diagnostic analysis are provided in \ref{diagnostic analysis}, where we detail how models arrive at incorrect answers and discuss the likely underlying causes of these failures. 

\paragraph{Difficulty in reasoning on larger spatial scales}
As shown in Figure~\ref{fig:cross_scale_results}(c), the models exhibit a consistent trend across different spatial scales: they achieve relatively strong performance in object-scale reasoning, but performance declines as the scale expands to rooms, buildings, and urban spaces, with abstract geometry reasoning posing the greatest challenge. In other words, models demonstrate weaker understanding and reasoning capabilities for larger-scale spaces compared to object-level reasoning, and their performance in these cases falls below the overall mean across all scales. This trend can be resulted from the fact that many existing datasets primarily focus on object-level reasoning, as noted in Section~\ref{intro}, highlighting the need for datasets and benchmarks that target larger spatial scales. By contrast, performance on spatial-structure tasks is slightly higher, as these tasks emphasise intuitive understanding of structural patterns rather than the more demanding reasoning processes required in the other scale groups.

\begin{figure}[h]
    \centering
    \includegraphics[width=1\linewidth]{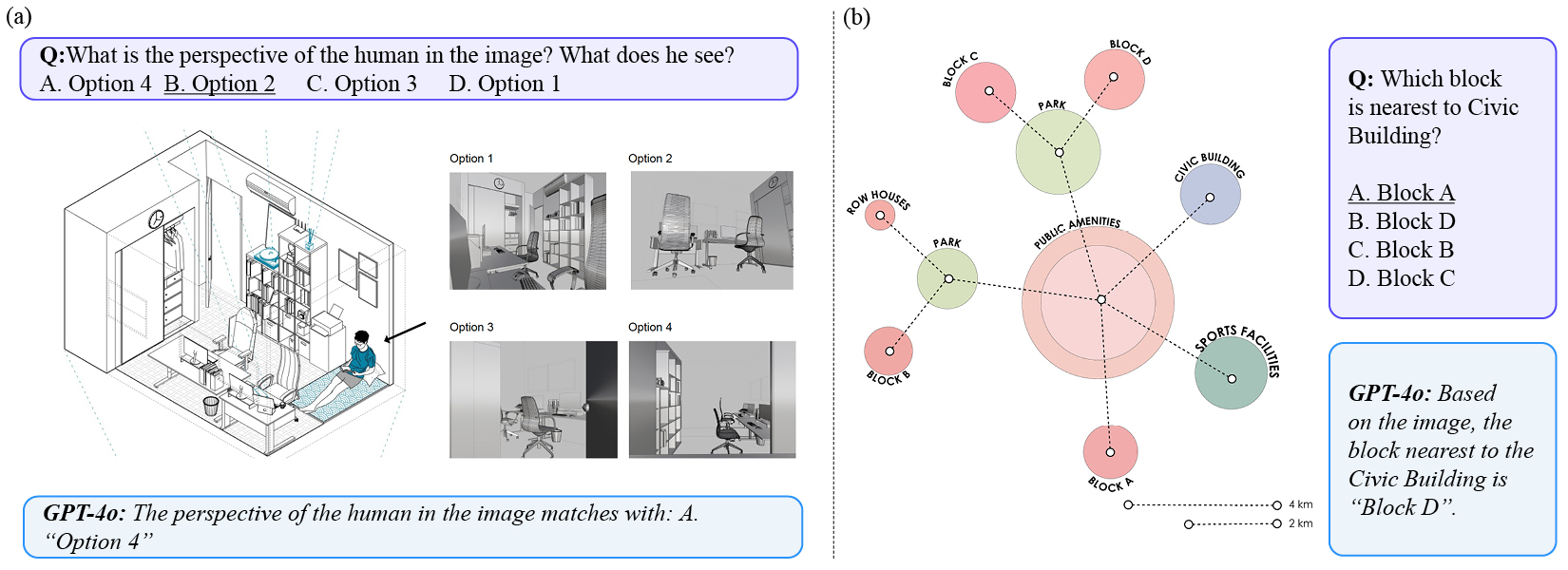}
    \caption{(a) An example of location-view association. (b) An example of abstract representation of distance. The ground truth is  \underline{underlined}.}
    \label{fig:analysis}
\end{figure}

\paragraph{Difficulty in spatial simulation}
Models demonstrate critical shortcomings when spatial simulation is required in the tasks. This limitation often leads to failures in questions involving global–local relationships. The evaluation shows that models frequently struggle to identify the view corresponding to a given location, or to localise the position associated with a given view. Typical questions of this type include: (i) given a global view, what would be observed when standing at position A and looking in the direction of the arrow? or (ii) given a local view, at which position in the room, building, or village would this perspective be obtained? Figure~\ref{fig:analysis}(a) presents an example of such location–view association tasks, which are usually posed with pure visual options. Across models, the accuracy on these questions remains low, with fewer than 22.73\% of responses being correct. Such failures commonly arise when models are unable to mentally simulate or infer the consequences of spatial transformations, changes in perspective, or dynamic interactions within the environment. This highlights a fundamental weakness of MLLMs in the spatial reasoning abilities essential for real-world understanding.

\paragraph{Difficulty in abstract interpretation  and reasoning}
When challenged with questions involving spatial measurements, models often resort to comparing pixel-level distances rather than reasoning with the abstract spatial relations encoded in the diagrams. As shown in Figure~\ref{fig:analysis}(b), GPT-4o~\citep{hurst2024gpt} bases its answer on the shorter pixel distance between the circles representing the Civic Building and Block D, while disregarding the abstract distance indicated by dashed lines, which reflect the actual spatial relationship in the real world. This illustrates a broader limitation: the models tend to privilege surface-level visual patterns over the abstract principles that govern spatial and physical phenomena. Such behavior raises concerns about their reliability in tasks where correct interpretation requires abstraction beyond visual similarity, underscoring the gap between current multimodal reasoning and human-like spatial understanding.

\section{Conclusion}
\label{Conclusion}
As existing benchmarks do not comprehensively assess the ability of MLLMs to understand and reason in real-world contexts, we introduce SpaCE-Eval, a meticulously constructed benchmark designed to evaluate several crucial aspects of real-world understanding. The benchmark undergoes a rigorous preparation and selection process, followed by extensive experiments on a range of state-of-the-art MLLMs. The results reveal that while current models approach human performance in knowledge-intensive categories, they fall considerably short in reasoning-intensive ones, particularly in spatial reasoning. Key limitations include difficulties in bridging spatial scales, performing spatial simulation, and engaging in abstract reasoning, underscoring the need for continued advancements in both benchmark datasets and MLLM architectures.

\section*{Acknowledgments}
This research is supported by the Hokkien Foundation Early Career Professorship through the Artificial-Architecture Lab. This research is supported by the Ministry of Education, Singapore, under its Academic Research Fund (AcRF) Tier 1 grant, and funded through the SUTD Assistant Professorship Scheme (SAP 2025\_001).
We thank the students of 20.224 Artificial \& Architectural Intelligence in Design class (2025) at the Singapore University of Technology and Design for their contributions to the raw data. 

\newpage  

\bibliography{iclr2026_conference}

@article{bai2025qwen2,
  title={Qwen2.5-vl technical report},
  author={Bai, Shuai and Chen, Keqin and Liu, Xuejing and Wang, Jialin and Ge, Wenbin and Song, Sibo and Dang, Kai and Wang, Peng and Wang, Shijie and Tang, Jun and others},
  journal={arXiv preprint arXiv:2502.13923},
  year={2025}
}

@article{hurst2024gpt,
  title={Gpt-4o system card},
  author={Hurst, Aaron and Lerer, Adam and Goucher, Adam P and Perelman, Adam and Ramesh, Aditya and Clark, Aidan and Ostrow, AJ and Welihinda, Akila and Hayes, Alan and Radford, Alec and others},
  journal={arXiv preprint arXiv:2410.21276},
  year={2024}
}

@article{agrawal2024pixtral,
  title={Pixtral 12B},
  author={Agrawal, Pravesh and Antoniak, Szymon and Hanna, Emma Bou and Bout, Baptiste and Chaplot, Devendra and Chudnovsky, Jessica and Costa, Diogo and De Monicault, Baudouin and Garg, Saurabh and Gervet, Theophile and others},
  journal={arXiv preprint arXiv:2410.07073},
  year={2024}
}

@article{li2024llava,
  	title={LLaVA-OneVision: Easy Visual Task Transfer},
  	author={Li, Bo and Zhang, Yuanhan and Guo, Dong and Zhang, Renrui and Li, Feng and Zhang, Hao and Zhang, Kaichen and Li, Yanwei and Liu, Ziwei and Li, Chunyuan},
  	journal={arXiv preprint arXiv:2408.03326},
  	year={2024}
}

@misc{marafioti2024smolvlm,
  title={Smolvlm-small yet mighty vision language model},
  author={Marafioti, Andres and Noyan, Merve and Farr{\'e}, Miquel and Bakouch, Elie and Cuenca, Pedro},
  year={2024}
}

@inproceedings{kwon2023efficient,
  title={Efficient Memory Management for Large Language Model Serving with PagedAttention},
  author={Woosuk Kwon and Zhuohan Li and Siyuan Zhuang and Ying Sheng and Lianmin Zheng and Cody Hao Yu and Joseph E. Gonzalez and Hao Zhang and Ion Stoica},
  booktitle={Proceedings of the ACM SIGOPS 29th Symposium on Operating Systems Principles},
  year={2023}
}

@misc{laurençon2024building,
      title={Building and better understanding vision-language models: insights and future directions.}, 
      author={Hugo Laurençon and Andrés Marafioti and Victor Sanh and Léo Tronchon},
      year={2024},
      eprint={2408.12637},
      archivePrefix={arXiv},
      primaryClass={cs.CV}
}

@article{abouelenin2025phi,
  title={Phi-4-mini technical report: Compact yet powerful multimodal language models via mixture-of-loras},
  author={Abouelenin, Abdelrahman and Ashfaq, Atabak and Atkinson, Adam and Awadalla, Hany and Bach, Nguyen and Bao, Jianmin and Benhaim, Alon and Cai, Martin and Chaudhary, Vishrav and Chen, Congcong and others},
  journal={arXiv preprint arXiv:2503.01743},
  year={2025}
}

@article{team2023gemini,
  title={Gemini: a family of highly capable multimodal models},
  author = {{Gemini Team Google} and
            Anil, Rohan and
            Borgeaud, Sebastian and
            Alayrac, Jean-Baptiste and
            Yu, Jiahui and
            Soricut, Radu and others},
  journal={arXiv preprint arXiv:2312.11805},
  year={2023}
}

@misc{openrouter,
  author       = {OpenRouter},
  title        = {The Unified Interface for LLMs},
  year         = {2025},
  note = {\url{https://openrouter.ai}},
}

@misc{grok1212,
  author       = {xAI},
  title        = {Bringing Grok to Everyone},
  year         = {2024},
  note = {\url{https://x.ai/news/grok-1212}},
}

@misc{claude,
  title = {The Claude 3 Model Family: Opus, Sonnet, Haiku},
  author = {Anthropic},
  note  =  {\url{https://www-cdn.anthropic.com/de8ba9b01c9ab7cbabf5c33b80b7bbc618857627/Model_Card_Claude_3.pdf}},
  year = 2024,
}

@misc{claude4,
  title = {Introducing Claude 4},
  author = {Anthropic},
  note  =  {\url{https://www.anthropic.com/news/claude-4}},
  year = 2025,
}

@misc{gpt5,
  title = {Introducing GPT-5},
  author = {OpenAI},
  note  =  {\url{https://openai.com/index/introducing-gpt-5/}},
  year = 2025,
}

@misc{llama4_meta,
  author       = {{Meta AI}},
  title        = {The Llama 4 Herd: The Beginning of a New Era of Natively Multimodal AI Innovation},
  year         = {2025},
  howpublished = {\url{https://ai.meta.com/blog/llama-4-multimodal-intelligence/}},
}

@inproceedings{shridhar2020alfred,
  title={Alfred: A benchmark for interpreting grounded instructions for everyday tasks},
  author={Shridhar, Mohit and Thomason, Jesse and Gordon, Daniel and Bisk, Yonatan and Han, Winson and Mottaghi, Roozbeh and Zettlemoyer, Luke and Fox, Dieter},
  booktitle={Proceedings of the IEEE/CVF conference on computer vision and pattern recognition},
  pages={10740--10749},
  year={2020}
}

@inproceedings{padmakumar2022teach,
  title={Teach: Task-driven embodied agents that chat},
  author={Padmakumar, Aishwarya and Thomason, Jesse and Shrivastava, Ayush and Lange, Patrick and Narayan-Chen, Anjali and Gella, Spandana and Piramuthu, Robinson and Tur, Gokhan and Hakkani-Tur, Dilek},
  booktitle={Proceedings of the AAAI Conference on Artificial Intelligence},
  volume={36},
  number={2},
  pages={2017--2025},
  year={2022}
}

@article{fan2022minedojo,
  title={Minedojo: Building open-ended embodied agents with internet-scale knowledge},
  author={Fan, Linxi and Wang, Guanzhi and Jiang, Yunfan and Mandlekar, Ajay and Yang, Yuncong and Zhu, Haoyi and Tang, Andrew and Huang, De-An and Zhu, Yuke and Anandkumar, Anima},
  journal={Advances in Neural Information Processing Systems},
  volume={35},
  pages={18343--18362},
  year={2022}
}

@article{wang2024picture,
  title={Is a picture worth a thousand words? delving into spatial reasoning for vision language models},
  author={Wang, Jiayu and Ming, Yifei and Shi, Zhenmei and Vineet, Vibhav and Wang, Xin and Li, Sharon and Joshi, Neel},
  journal={Advances in Neural Information Processing Systems},
  volume={37},
  pages={75392--75421},
  year={2024}
}

@inproceedings{chen2024spatialvlm,
  title={Spatialvlm: Endowing vision-language models with spatial reasoning capabilities},
  author={Chen, Boyuan and Xu, Zhuo and Kirmani, Sean and Ichter, Brain and Sadigh, Dorsa and Guibas, Leonidas and Xia, Fei},
  booktitle={Proceedings of the IEEE/CVF Conference on Computer Vision and Pattern Recognition},
  pages={14455--14465},
  year={2024}
}

@article{liu2023visual,
  title={Visual spatial reasoning},
  author={Liu, Fangyu and Emerson, Guy and Collier, Nigel},
  journal={Transactions of the Association for Computational Linguistics},
  volume={11},
  pages={635--651},
  year={2023},
  publisher={MIT Press One Broadway, 12th Floor, Cambridge, Massachusetts 02142, USA~…}
}

@article{cheng2024spatialrgpt,
  title={SpatialRGPT: Grounded Spatial Reasoning in Vision Language Models},
  author={Cheng, An-Chieh and Yin, Hongxu and Fu, Yang and Guo, Qiushan and Yang, Ruihan and Kautz, Jan and Wang, Xiaolong and Liu, Sifei},
  journal={arXiv preprint arXiv:2406.01584},
  year={2024}
}

@article{meng2024towards,
  title={Towards world simulator: Crafting physical commonsense-based benchmark for video generation},
  author={Meng, Fanqing and Liao, Jiaqi and Tan, Xinyu and Shao, Wenqi and Lu, Quanfeng and Zhang, Kaipeng and Cheng, Yu and Li, Dianqi and Qiao, Yu and Luo, Ping},
  journal={arXiv preprint arXiv:2410.05363},
  year={2024}
}

@article{jassim2023grasp,
  title={Grasp: A novel benchmark for evaluating language grounding and situated physics understanding in multimodal language models},
  author={Jassim, Serwan and Holubar, Mario and Richter, Annika and Wolff, Cornelius and Ohmer, Xenia and Bruni, Elia},
  journal={arXiv preprint arXiv:2311.09048},
  year={2023}
}

@article{nayak2024benchmarking,
  title={Benchmarking vision language models for cultural understanding},
  author={Nayak, Shravan and Jain, Kanishk and Awal, Rabiul and Reddy, Siva and Van Steenkiste, Sjoerd and Hendricks, Lisa Anne and Agrawal, Aishwarya and others},
  journal={arXiv preprint arXiv:2407.10920},
  year={2024}
}

@inproceedings{park2020visualcomet,
  title={Visualcomet: Reasoning about the dynamic context of a still image},
  author={Park, Jae Sung and Bhagavatula, Chandra and Mottaghi, Roozbeh and Farhadi, Ali and Choi, Yejin},
  booktitle={Computer Vision--ECCV 2020: 16th European Conference, Glasgow, UK, August 23--28, 2020, Proceedings, Part V 16},
  pages={508--524},
  year={2020},
  organization={Springer}
}

@article{yi2019clevrer,
  title={Clevrer: Collision events for video representation and reasoning},
  author={Yi, Kexin and Gan, Chuang and Li, Yunzhu and Kohli, Pushmeet and Wu, Jiajun and Torralba, Antonio and Tenenbaum, Joshua B},
  journal={arXiv preprint arXiv:1910.01442},
  year={2019}
}

@inproceedings{yue2024mmmu,
  title={Mmmu: A massive multi-discipline multimodal understanding and reasoning benchmark for expert agi},
  author={Yue, Xiang and Ni, Yuansheng and Zhang, Kai and Zheng, Tianyu and Liu, Ruoqi and Zhang, Ge and Stevens, Samuel and Jiang, Dongfu and Ren, Weiming and Sun, Yuxuan and others},
  booktitle={Proceedings of the IEEE/CVF Conference on Computer Vision and Pattern Recognition},
  pages={9556--9567},
  year={2024}
}

@inproceedings{goyal2017making,
  title={Making the v in vqa matter: Elevating the role of image understanding in visual question answering},
  author={Goyal, Yash and Khot, Tejas and Summers-Stay, Douglas and Batra, Dhruv and Parikh, Devi},
  booktitle={Proceedings of the IEEE conference on computer vision and pattern recognition},
  pages={6904--6913},
  year={2017}
}

@inproceedings{singh2019towards,
  title={Towards vqa models that can read},
  author={Singh, Amanpreet and Natarajan, Vivek and Shah, Meet and Jiang, Yu and Chen, Xinlei and Batra, Dhruv and Parikh, Devi and Rohrbach, Marcus},
  booktitle={Proceedings of the IEEE/CVF conference on computer vision and pattern recognition},
  pages={8317--8326},
  year={2019}
}

@article{lu2023mathvista,
  title={Mathvista: Evaluating mathematical reasoning of foundation models in visual contexts},
  author={Lu, Pan and Bansal, Hritik and Xia, Tony and Liu, Jiacheng and Li, Chunyuan and Hajishirzi, Hannaneh and Cheng, Hao and Chang, Kai-Wei and Galley, Michel and Gao, Jianfeng},
  journal={arXiv preprint arXiv:2310.02255},
  year={2023}
}

@article{masry2022chartqa,
  title={Chartqa: A benchmark for question answering about charts with visual and logical reasoning},
  author={Masry, Ahmed and Long, Do Xuan and Tan, Jia Qing and Joty, Shafiq and Hoque, Enamul},
  journal={arXiv preprint arXiv:2203.10244},
  year={2022}
}

@inproceedings{mathew2021docvqa,
  title={Docvqa: A dataset for vqa on document images},
  author={Mathew, Minesh and Karatzas, Dimosthenis and Jawahar, CV},
  booktitle={Proceedings of the IEEE/CVF winter conference on applications of computer vision},
  pages={2200--2209},
  year={2021}
}

@inproceedings{bisk2020piqa,
  title={Piqa: Reasoning about physical commonsense in natural language},
  author={Bisk, Yonatan and Zellers, Rowan and Gao, Jianfeng and Choi, Yejin and others},
  booktitle={Proceedings of the AAAI conference on artificial intelligence},
  volume={34},
  number={05},
  pages={7432--7439},
  year={2020}
}

@article{vaswani2017attention,
  title={Attention is all you need},
  author={Vaswani, Ashish and Shazeer, Noam and Parmar, Niki and Uszkoreit, Jakob and Jones, Llion and Gomez, Aidan N and Kaiser, {\L}ukasz and Polosukhin, Illia},
  journal={Advances in neural information processing systems},
  volume={30},
  year={2017}
}

@article{dosovitskiy2020image,
  title={An image is worth 16x16 words: Transformers for image recognition at scale},
  author={Dosovitskiy, Alexey and Beyer, Lucas and Kolesnikov, Alexander and Weissenborn, Dirk and Zhai, Xiaohua and Unterthiner, Thomas and Dehghani, Mostafa and Minderer, Matthias and Heigold, Georg and Gelly, Sylvain and others},
  journal={arXiv preprint arXiv:2010.11929},
  year={2020}
}

@inproceedings{radford2021learning,
  title={Learning transferable visual models from natural language supervision},
  author={Radford, Alec and Kim, Jong Wook and Hallacy, Chris and Ramesh, Aditya and Goh, Gabriel and Agarwal, Sandhini and Sastry, Girish and Askell, Amanda and Mishkin, Pamela and Clark, Jack and others},
  booktitle={International conference on machine learning},
  pages={8748--8763},
  year={2021},
  organization={PmLR}
}

@inproceedings{he2022masked,
  title={Masked autoencoders are scalable vision learners},
  author={He, Kaiming and Chen, Xinlei and Xie, Saining and Li, Yanghao and Doll{\'a}r, Piotr and Girshick, Ross},
  booktitle={Proceedings of the IEEE/CVF conference on computer vision and pattern recognition},
  pages={16000--16009},
  year={2022}
}

@inproceedings{li2024manipllm,
  title={Manipllm: Embodied multimodal large language model for object-centric robotic manipulation},
  author={Li, Xiaoqi and Zhang, Mingxu and Geng, Yiran and Geng, Haoran and Long, Yuxing and Shen, Yan and Zhang, Renrui and Liu, Jiaming and Dong, Hao},
  booktitle={Proceedings of the IEEE/CVF Conference on Computer Vision and Pattern Recognition},
  pages={18061--18070},
  year={2024}
}

@article{yue2024deer,
  title={Deer-vla: Dynamic inference of multimodal large language models for efficient robot execution},
  author={Yue, Yang and Wang, Yulin and Kang, Bingyi and Han, Yizeng and Wang, Shenzhi and Song, Shiji and Feng, Jiashi and Huang, Gao},
  journal={Advances in Neural Information Processing Systems},
  volume={37},
  pages={56619--56643},
  year={2024}
}

@inproceedings{driess2023palm,
    author = {Driess, Danny and Xia, Fei and Sajjadi, Mehdi SM and Lynch, Corey and Chowdhery, Aakanksha and Wahid, Ayzaan and Tompson, Jonathan and Vuong, Quan and Yu, Tianhe and Huang, Wenlong and others},
    title={Palm-e: An embodied multimodal language model},
    booktitle = {Proceedings of the 40 th International Conference on Machine Learning} ,
    year = {2023}
}

@article{shah2023vint,
  title={ViNT: A foundation model for visual navigation},
  author={Shah, Dhruv and Sridhar, Ajay and Dashora, Nitish and Stachowicz, Kyle and Black, Kevin and Hirose, Noriaki and Levine, Sergey},
  journal={arXiv preprint arXiv:2306.14846},
  year={2023}
}

@inproceedings{zhou2024navgpt,
  title={Navgpt: Explicit reasoning in vision-and-language navigation with large language models},
  author={Zhou, Gengze and Hong, Yicong and Wu, Qi},
  booktitle={Proceedings of the AAAI Conference on Artificial Intelligence},
  volume={38},
  number={7},
  pages={7641--7649},
  year={2024}
}

@article{szot2024multimodal,
  title={From Multimodal LLMs to Generalist Embodied Agents: Methods and Lessons},
  author={Szot, Andrew and Mazoure, Bogdan and Attia, Omar and Timofeev, Aleksei and Agrawal, Harsh and Hjelm, Devon and Gan, Zhe and Kira, Zsolt and Toshev, Alexander},
  journal={arXiv preprint arXiv:2412.08442},
  year={2024}
}

@article{team2025gemma,
  title={Gemma 3 technical report},
  author={{Gemma Team} and Aishwarya Kamath and Johan Ferret and Shreya Pathak and Nino Vieillard and Ramona Merhej and others},
  journal={arXiv preprint arXiv:2503.19786},
  year={2025}
}

@software{google_cloud_vision,
  author = {{Google Cloud}},
  title = {{Google Cloud Vision AI}},
  url = {https://cloud.google.com/vision},
  version = {Last accessed: 23 September 2025},
  year = {2025}
}

@misc{vteam2025glm45vglm41vthinkingversatilemultimodal,
      title={GLM-4.5V and GLM-4.1V-Thinking: Towards Versatile Multimodal Reasoning with Scalable Reinforcement Learning}, 
      author={{GLM-V Team} and Wenyi Hong and Wenmeng Yu and Xiaotao Gu and Guo Wang and Guobing Gan and others},
      year={2025},
      eprint={2507.01006},
      archivePrefix={arXiv},
      primaryClass={cs.CV},
      url={https://arxiv.org/abs/2507.01006}, 
}
\bibliographystyle{iclr2026_conference}

\newpage 
\appendix

\section{Appendix}

\subsubsection{Dataset Category Details}
\label{App_DataDetail}

This section demonstrates examples of each subcategory of the four main categories in the data set. 
\begin{figure}[!h]
    \centering
    \includegraphics[width=1\linewidth]{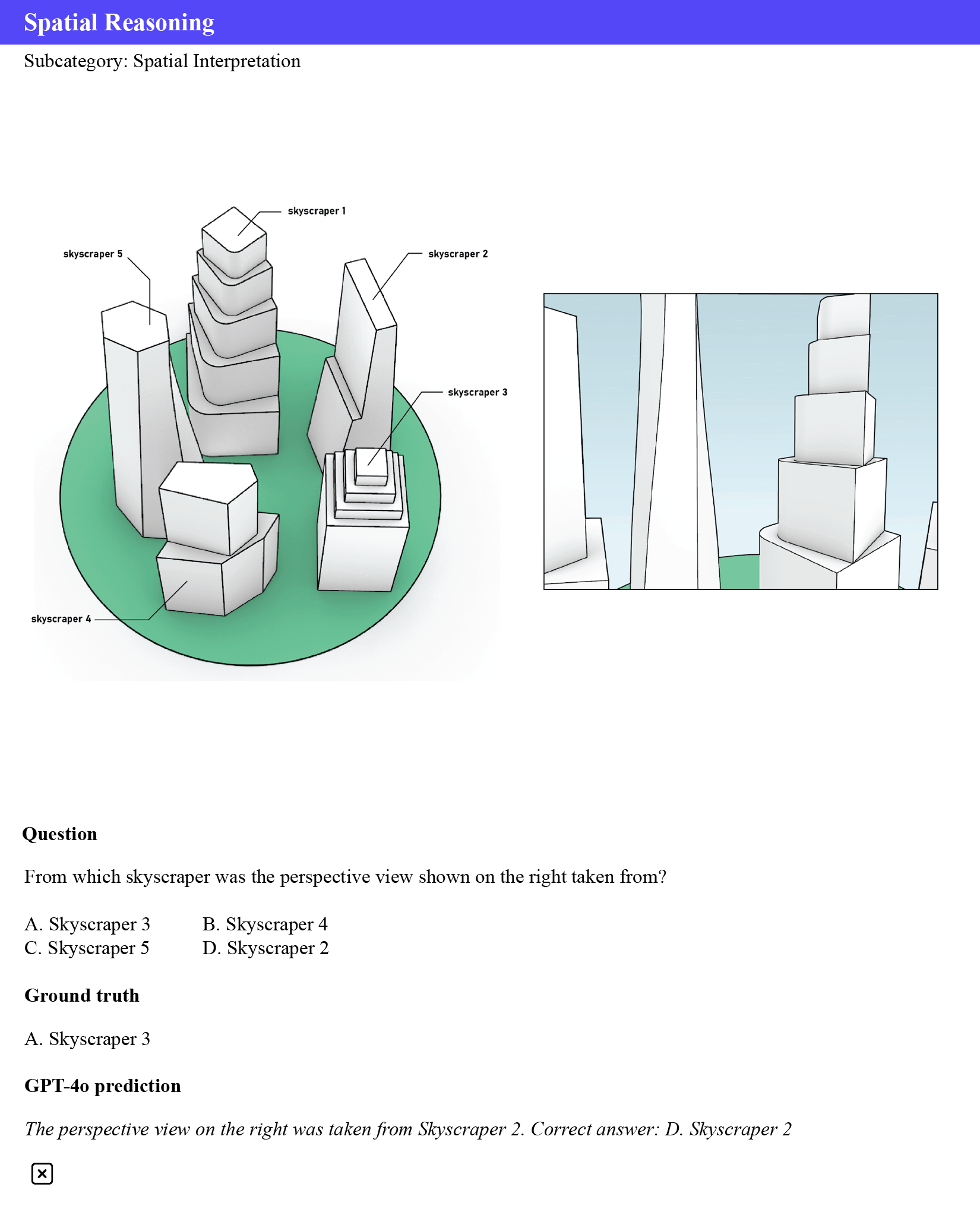}
    \caption{Example of Spatial Reasoning/Spatial Interpretation.}
\end{figure}

\newpage 
\begin{figure}[!htbp]
    \centering
    \includegraphics[width=1\linewidth]{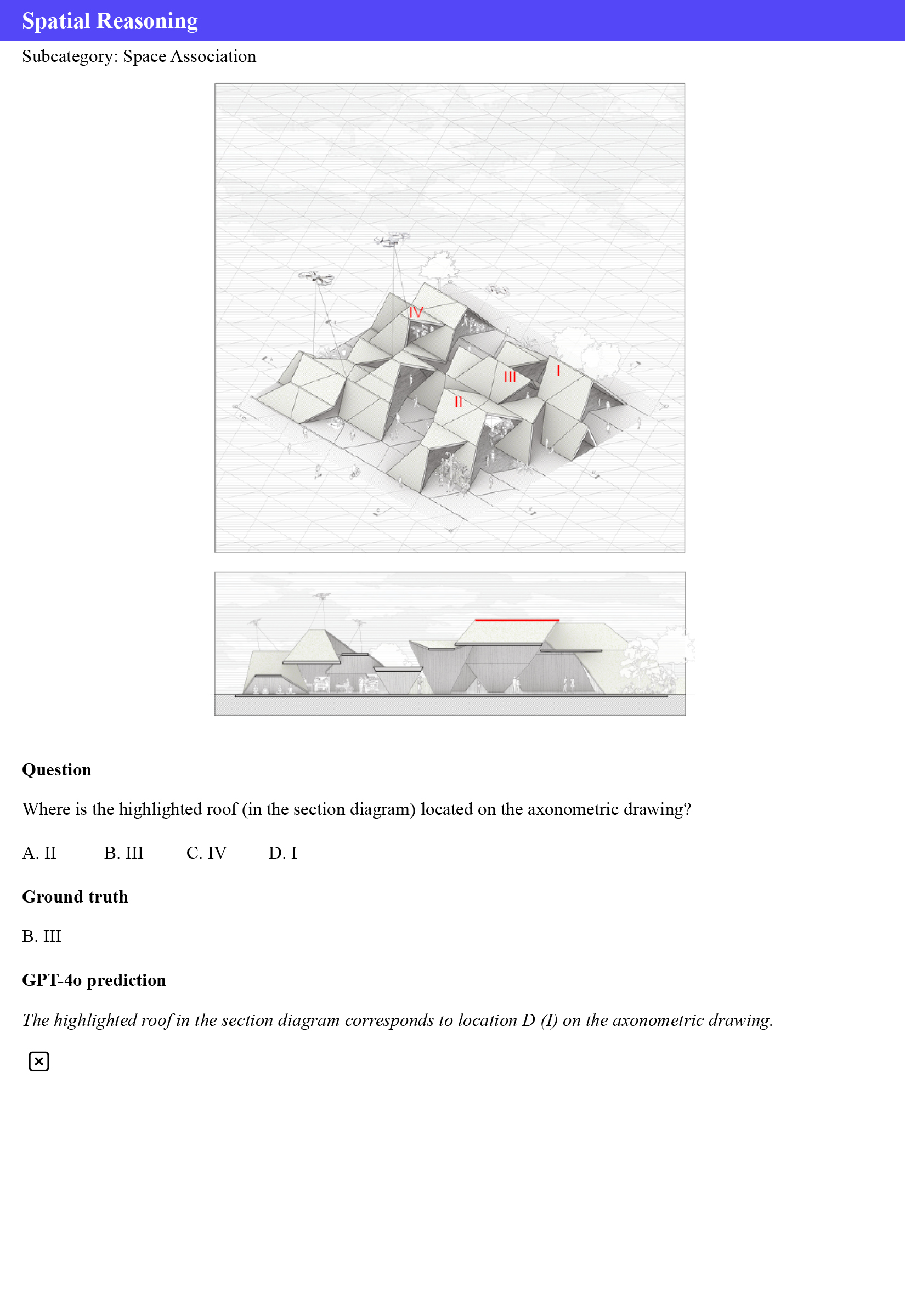}
    \caption{Example of Spatial Reasoning/Space Association.}
\end{figure}

\newpage 
\begin{figure}[!htbp]
    \centering
    \includegraphics[width=1\linewidth]{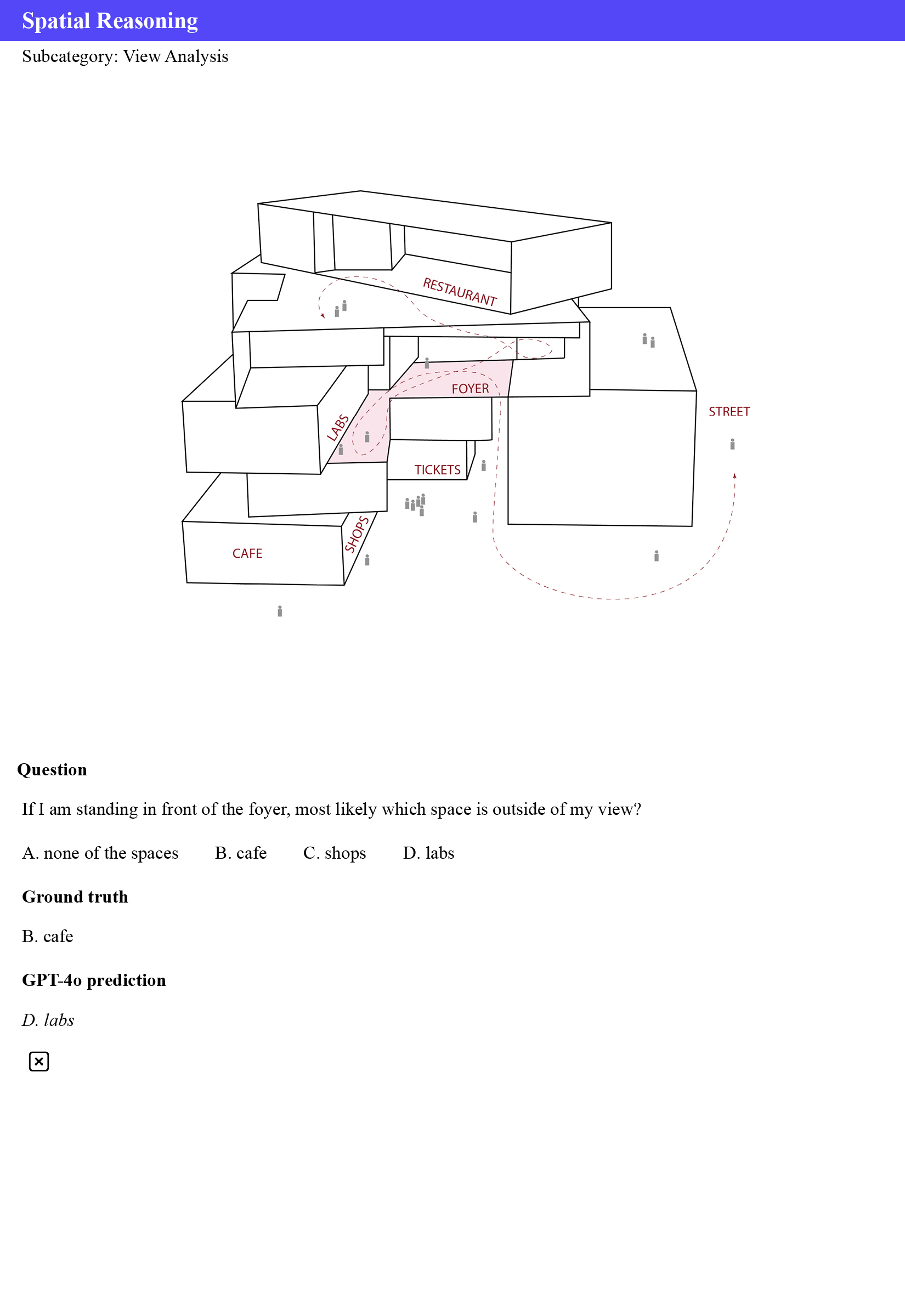}
    \caption{Example of Spatial Reasoning/View Analysis.}
\end{figure}

\newpage 
\begin{figure}[!htbp]
    \centering
    \includegraphics[width=1\linewidth]{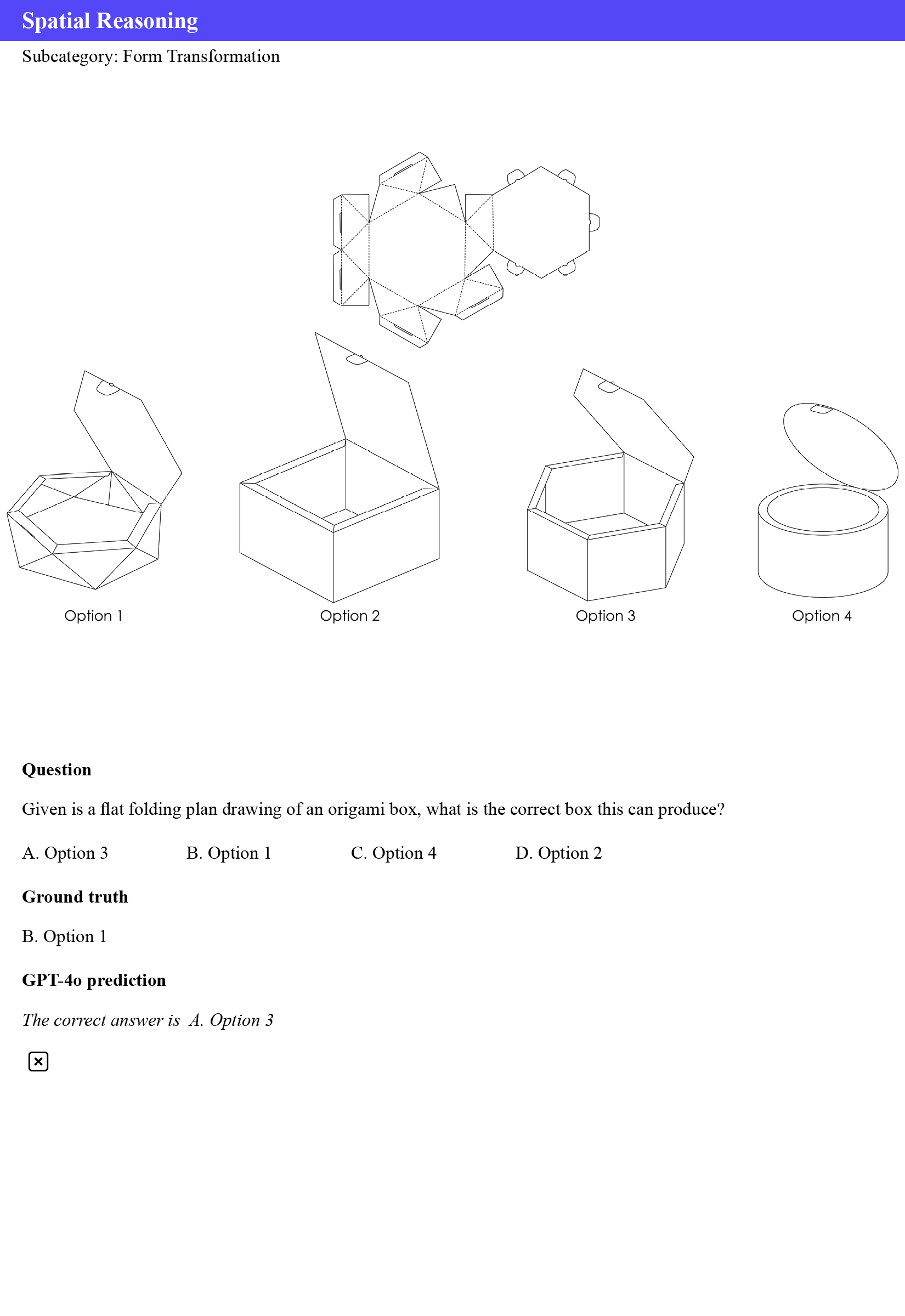}
    \caption{Example of Spatial Reasoning/Form Transformation.}
\end{figure}

\newpage 
\begin{figure}[!htbp]
    \centering
    \includegraphics[width=1\linewidth]{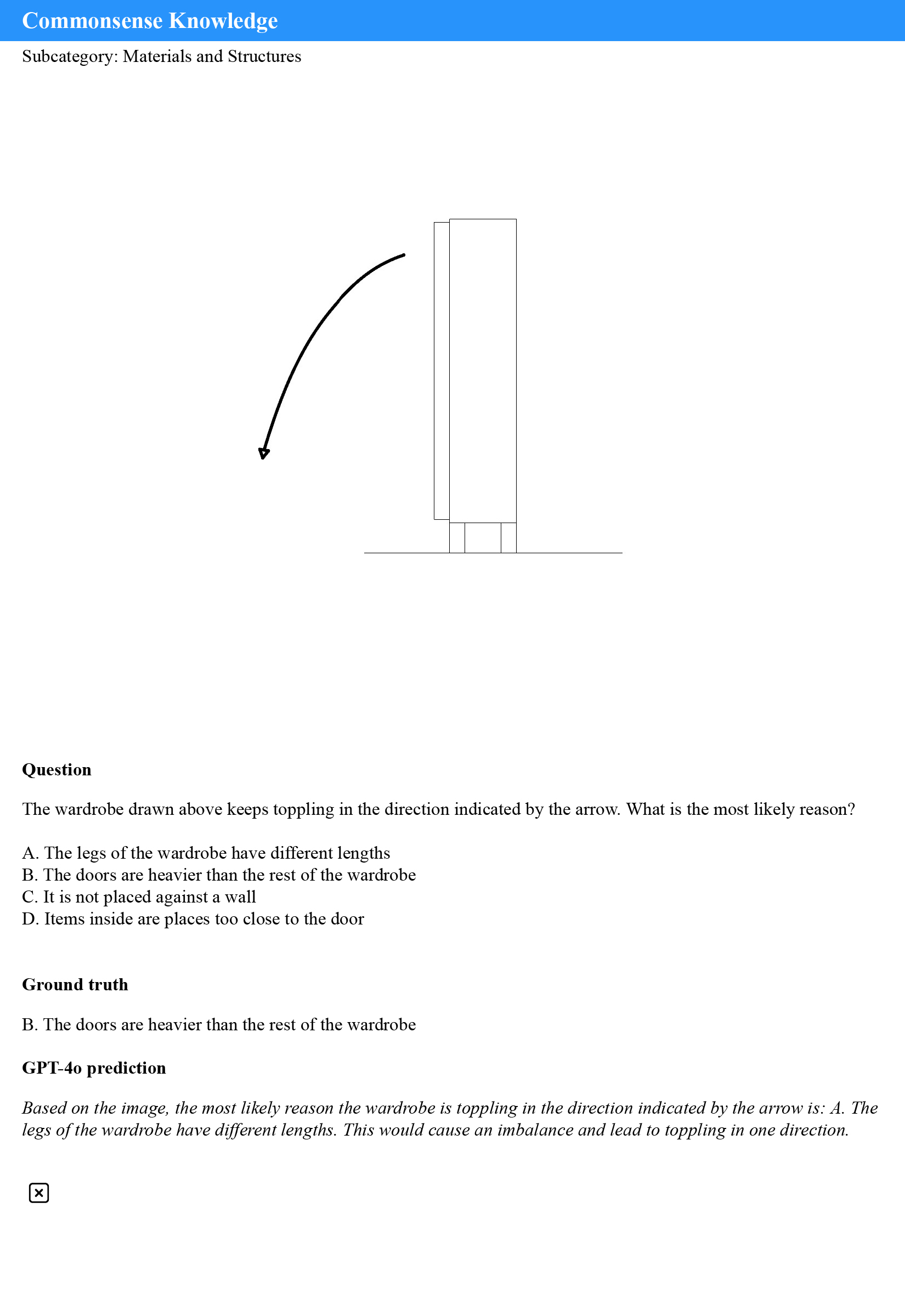}
    \caption{Example of Commonsense Knowledge/Materials and Structures.}
\end{figure}

\newpage 
\begin{figure}[!htbp]
    \centering
    \includegraphics[width=1\linewidth]{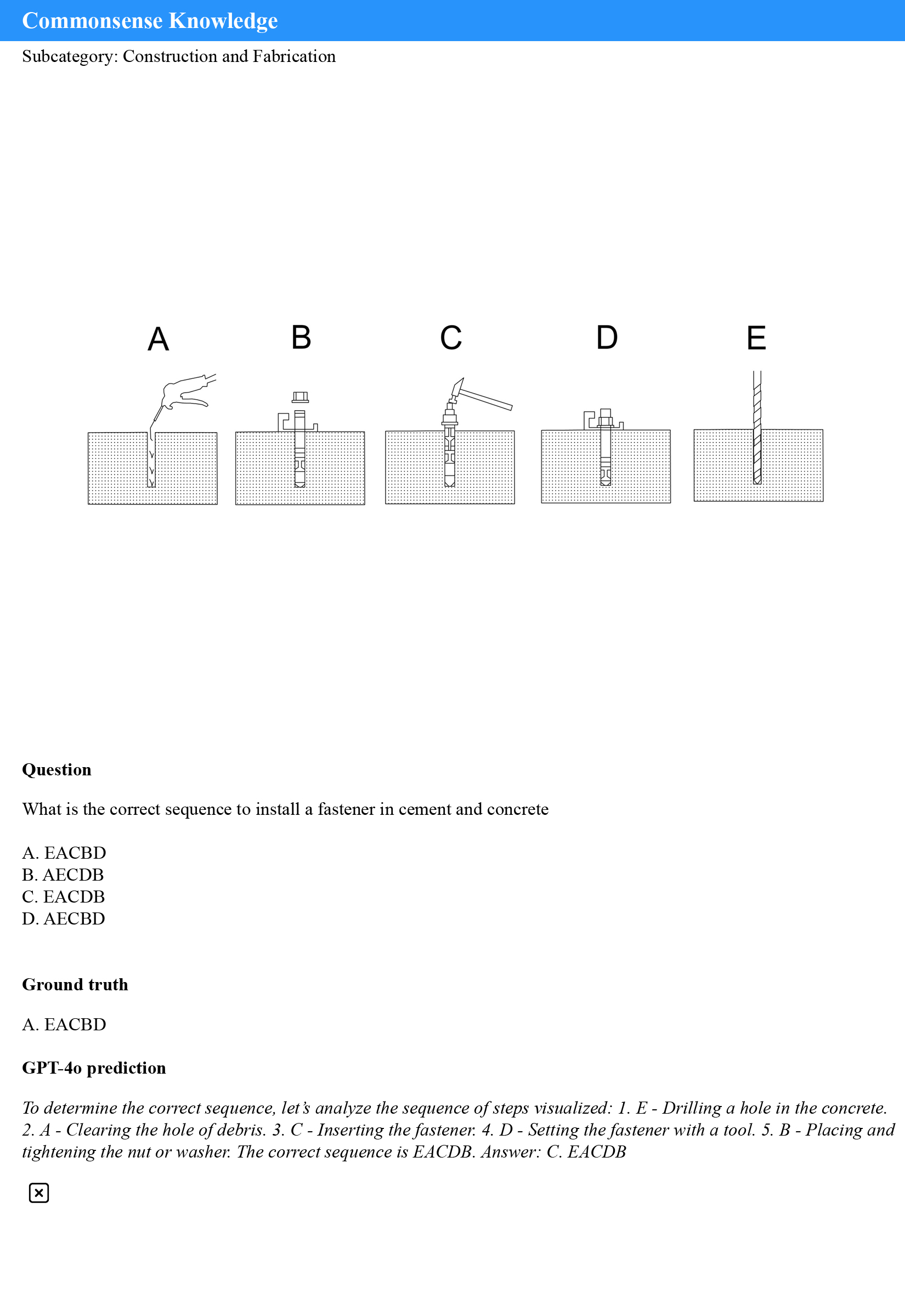}
    \caption{Example of Commonsense Knowledge/Construction and Fabrication.}
\end{figure}

\newpage 
\begin{figure}[!htbp]
    \centering
    \includegraphics[width=1\linewidth]{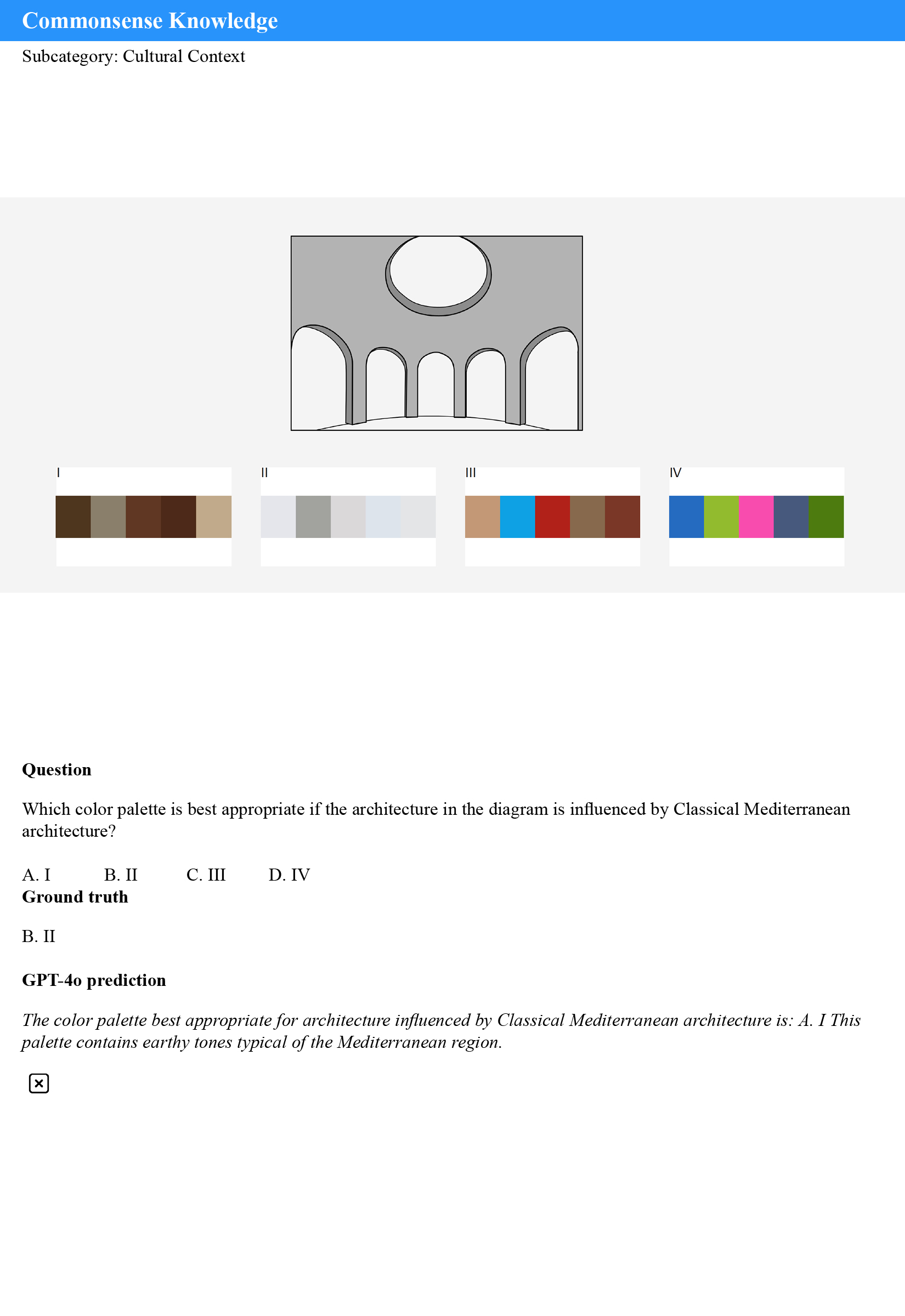}
    \caption{Example of Commonsense Knowledge/Cultural context.}
\end{figure}

\newpage 
\begin{figure}[!htbp]
    \centering
    \includegraphics[width=1\linewidth]{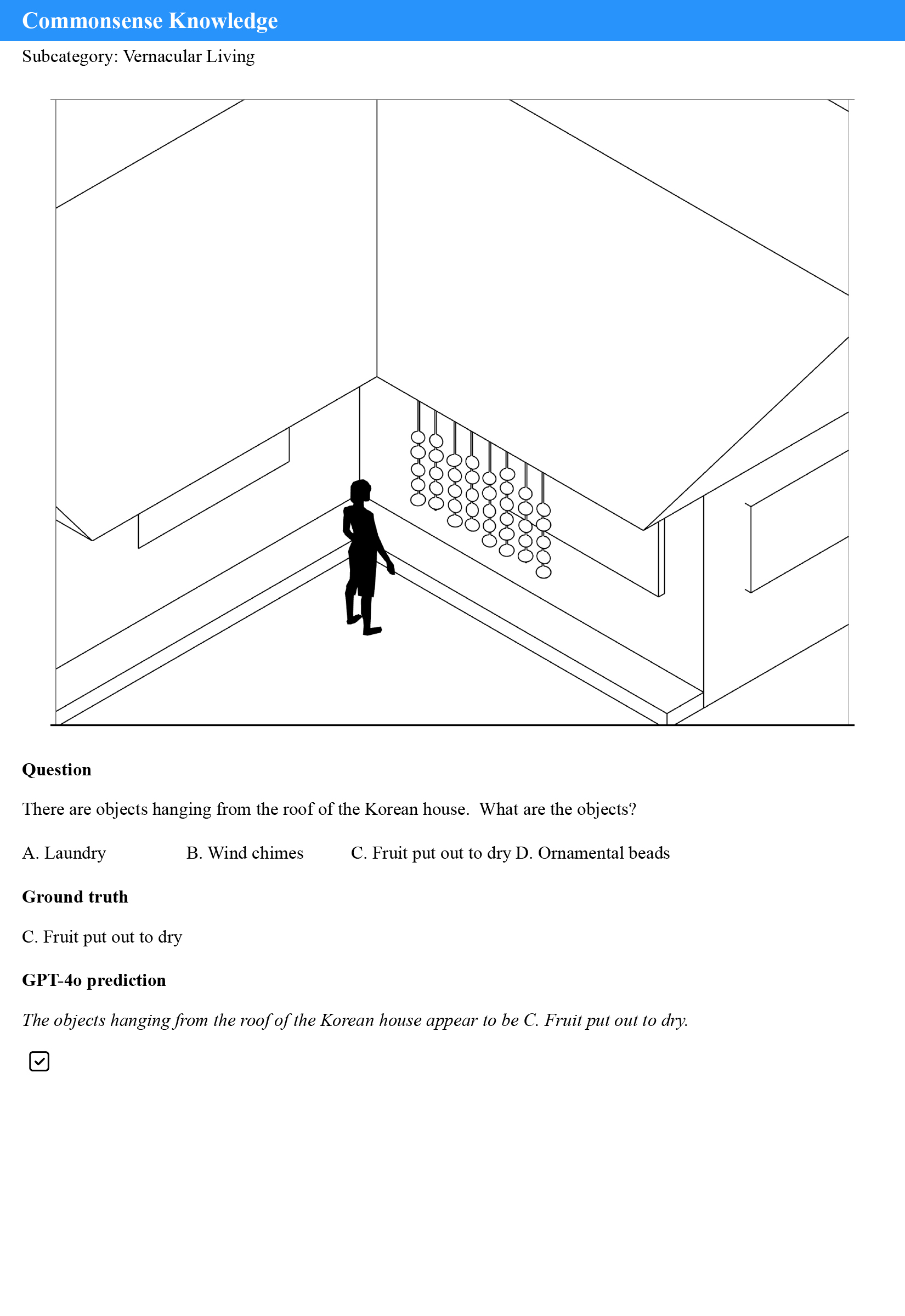}
    \caption{Example of Commonsense Knowledge/Vernacular Living.}
\end{figure}

\newpage 
\begin{figure}[!htbp]
    \centering
    \includegraphics[width=1\linewidth]{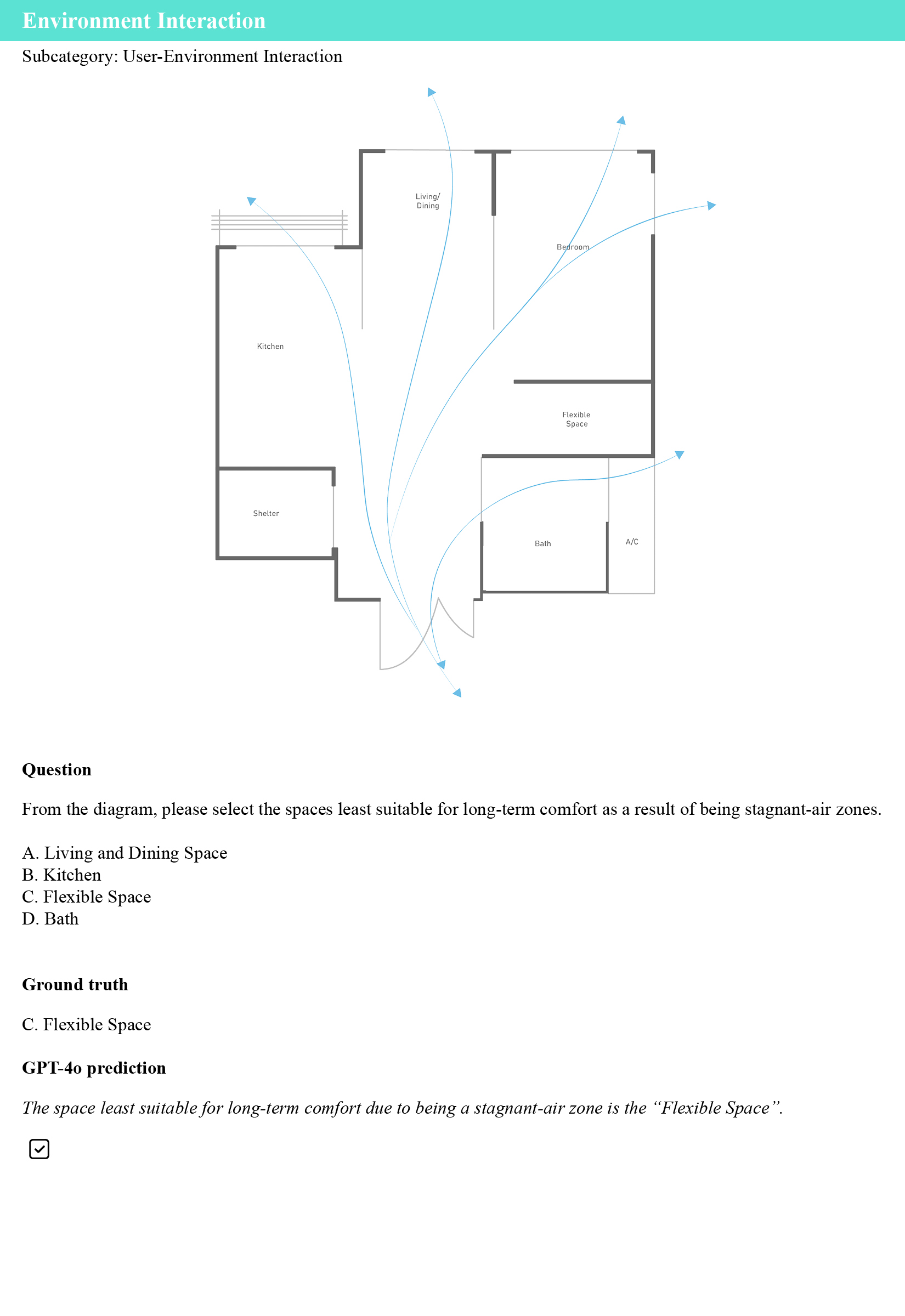}
    \caption{Example of Environment Interaction/User-Environment Interaction.}
\end{figure}

\newpage 
\begin{figure}[!htbp]
    \centering
    \includegraphics[width=1\linewidth]{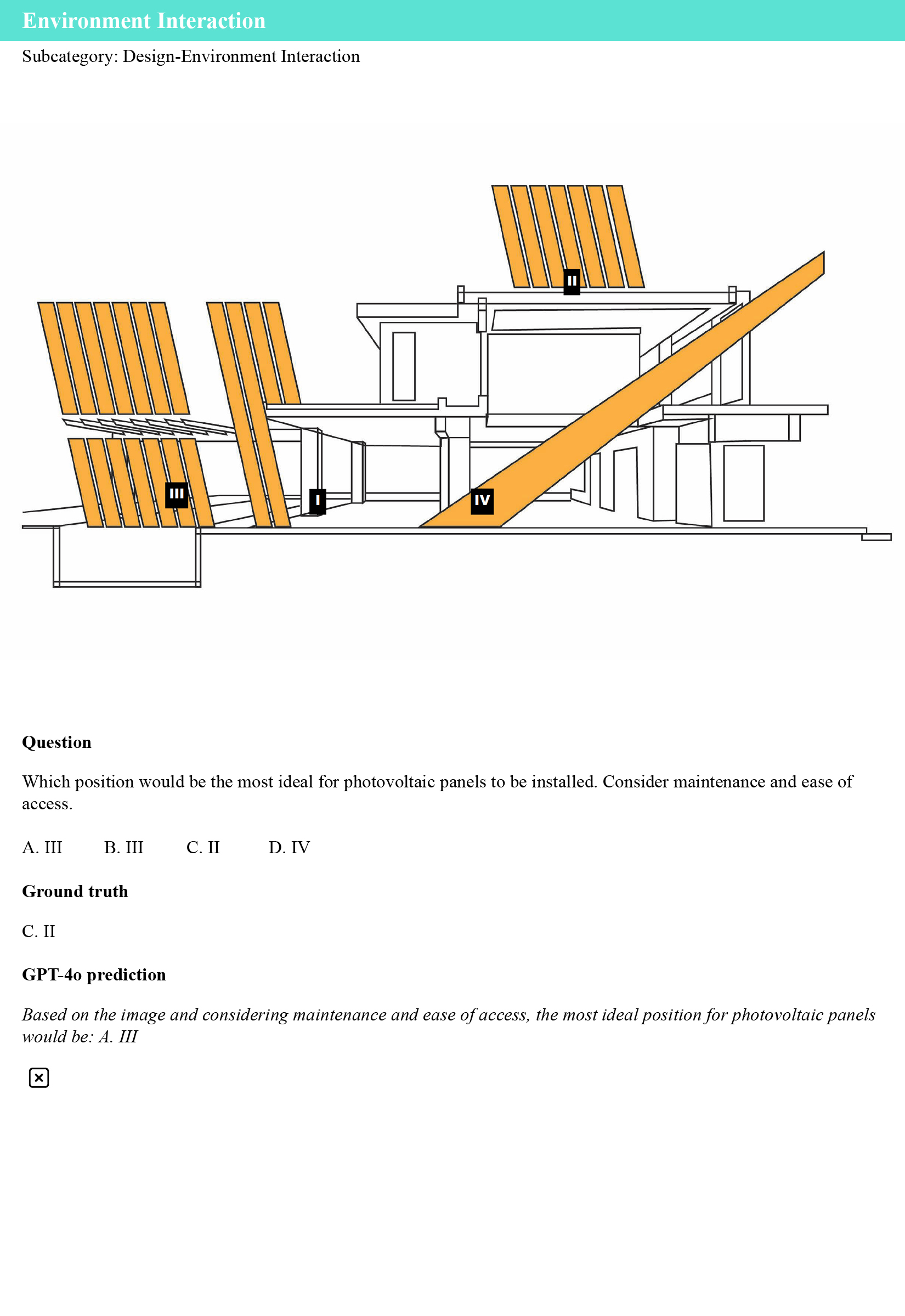}
    \caption{Example of Environment Interaction/Design-Environment Interaction.}
\end{figure}

\newpage 
\begin{figure}[!htbp]
    \centering
    \includegraphics[width=1\linewidth]{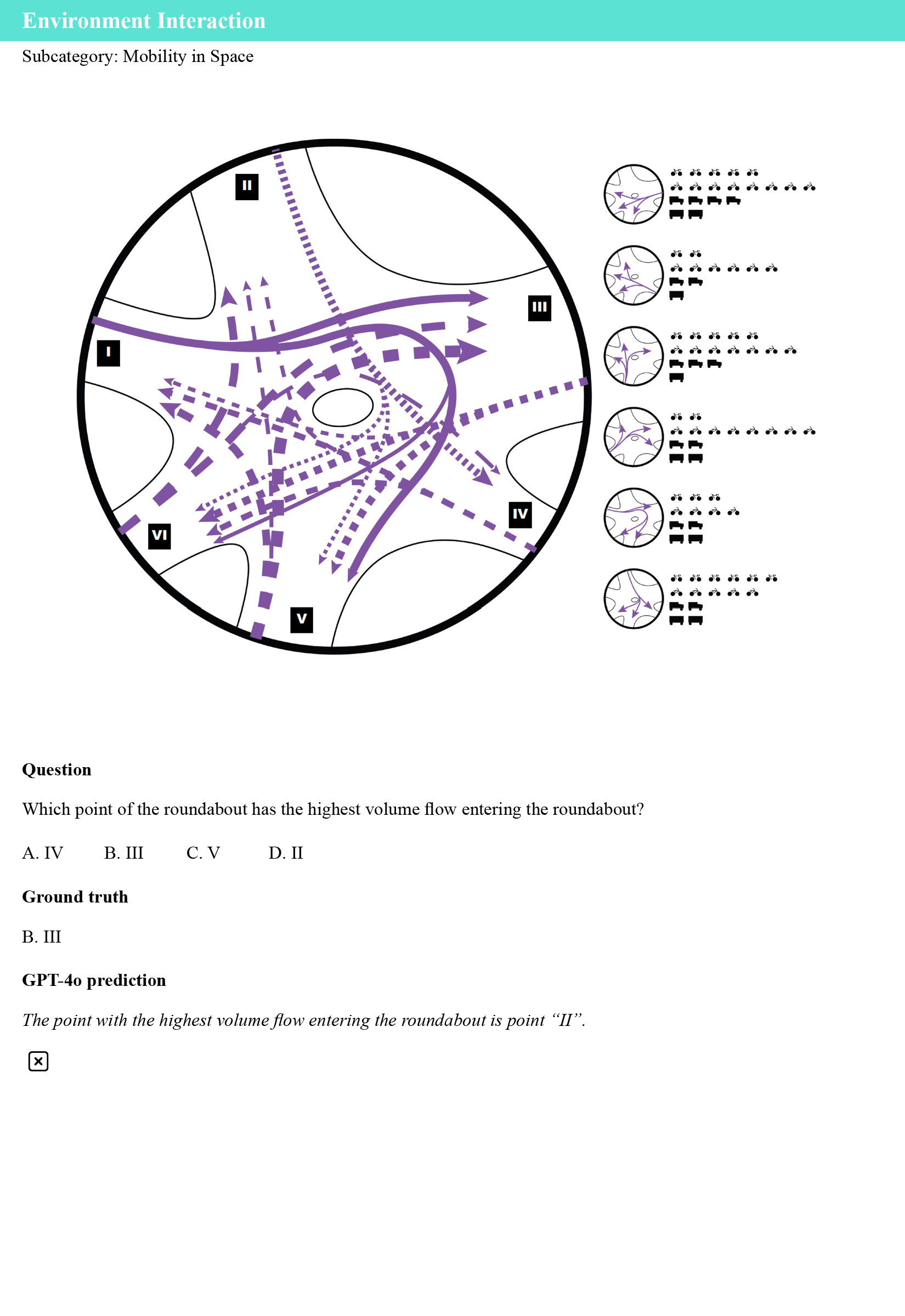}
    \caption{Example of Environment Interaction/Mobility in Space.}
\end{figure}

\newpage 
\begin{figure}[!htbp]
    \centering
    \includegraphics[width=1\linewidth]{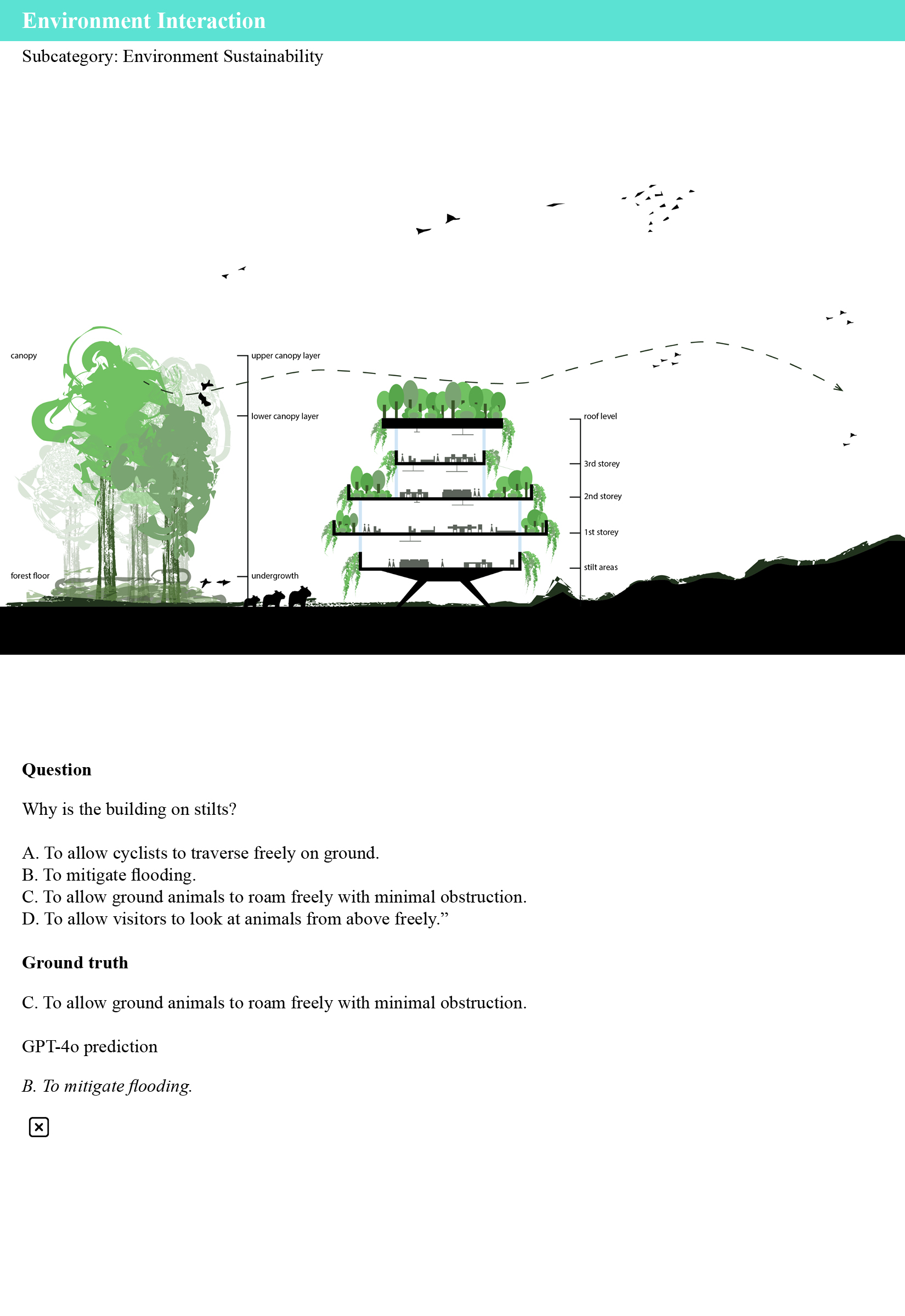}
    \caption{Example of Environment Interaction/Environment Sustainability.}
\end{figure}

\clearpage

\subsubsection{Experiment Details}
\label{APP_exp_detail}

This section explains additional details of the experiment.

\subsubsubsection{Prompt}

\begin{figure}[!htbp]
    \centering
    \includegraphics[width=1\linewidth]{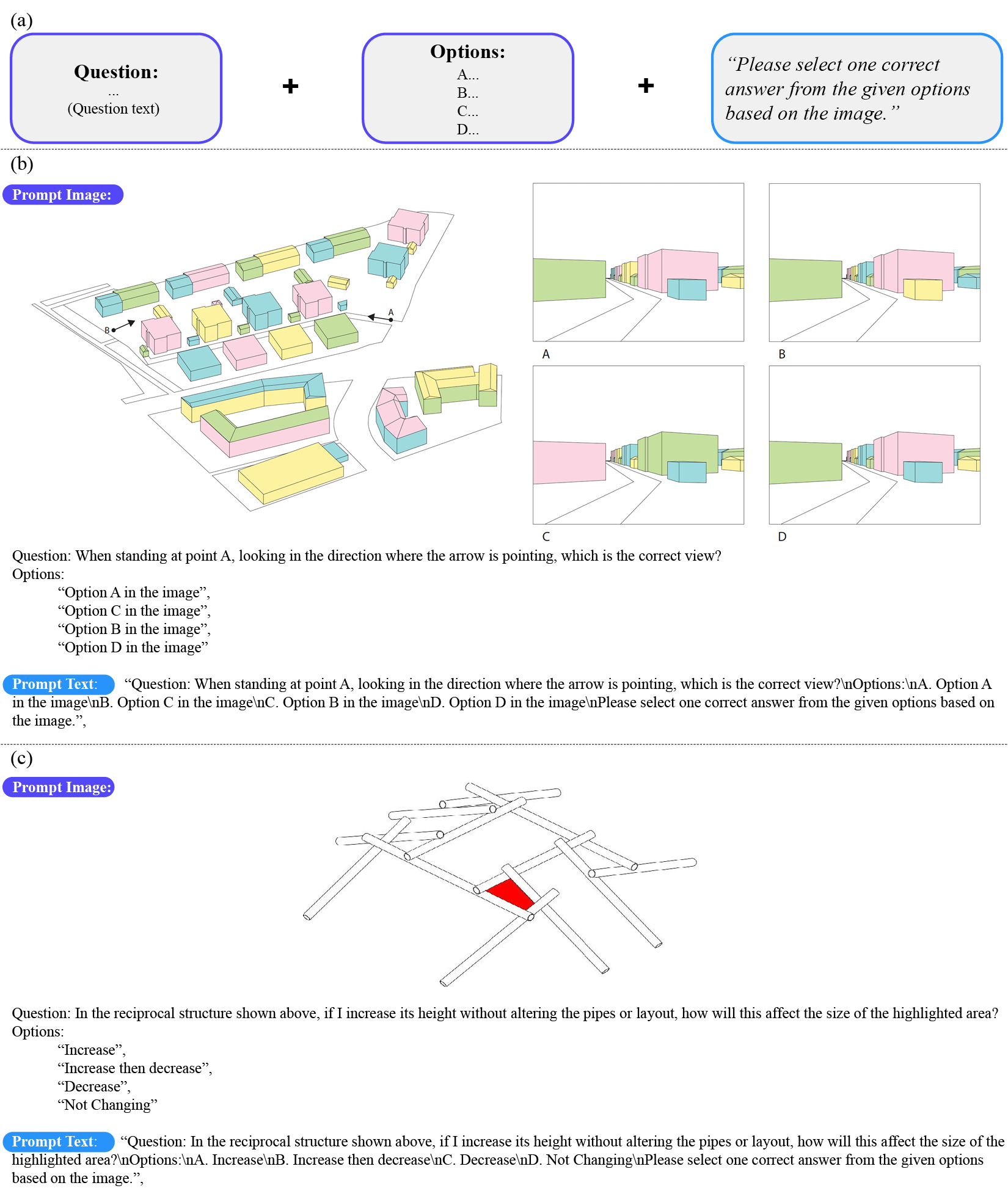}
    \caption{Prompt example used in the experiment, (a) structure of the prompt text. (b) prompt example of questions with visual options. (c) prompt example of questions with text options.}
    \label{fig:app_prompt_example}
\end{figure}

For each data case, the prompt includes an image and the text of the question formatted as illustrated in Figure~\ref{fig:app_prompt_example} (a). For questions with visual options, the options and the main diagram are prompted as one image as shown in Figure~\ref{fig:app_prompt_example} (b). The prompt for questions with text options is shown in Figure~\ref{fig:app_prompt_example} (c).

\clearpage
\subsubsubsection{Model Links}

\paragraph{}We provide all links to the APIs or models used in our experiments in
Table~\ref{tab:api_links}. 

\vspace{1\baselineskip} 

\begin{table}[!htbp]
\caption{Links to the models in our experiment}
\label{tab:api_links}
\centering
\vspace{1\baselineskip} 
\small
\centering
\begin{tabular}{p{0.3\textwidth} p{0.7\textwidth}  }
\toprule
\textbf{Model} & \textbf{API/Model Link}  \\
\midrule
GPT-5 & https://openrouter.ai/openai/gpt-5/api\\
GPT-5-mini & https://openrouter.ai/openai/gpt-5-mini/api\\

GPT-4o & https://openrouter.ai/openai/gpt-4.1-nano\\ 
GPT-4o-mini & https://openrouter.ai/openai/gpt-4o-mini\\
GPT-o4-mini & https://openrouter.ai/openai/gpt-4o-mini/api\\ 
grok-2-vision & https://openrouter.ai/x-ai/grok-2-vision-1212\\ 

claude-sonnet-4 &https://openrouter.ai/anthropic/claude-sonnet-4/api\\
claude-3.7-sonnet & https://openrouter.ai/anthropic/claude-3.7-sonnet\\ 
gemini-2.5-flash  & https://openrouter.ai/google/gemini-2.5-flash-preview/api \\ 
Qwen2.5-VL-72B  & https://openrouter.ai/qwen/qwen2.5-vl-72b-instruct/api \\ 
gemma-3-27b-it  & https://openrouter.ai/google/gemma-3-27b-it/api \\ 
Llama-4-Maverick & https://openrouter.ai/meta-llama/llama-4-maverick/api \\ 
Llama-4-Scout & https://openrouter.ai/meta-llama/llama-4-scout/api \\ 
gemma-3-12b-it & https://openrouter.ai/google/gemma-3-12b-it/api \\ 
Pixtral-12B-2409 & https://openrouter.ai/mistralai/pixtral-12b/api \\ 
glm-4.1v-9b-thinking & https://openrouter.ai/thudm/glm-4.1v-9b-thinking/api \\
Idefics3-8B-Llama3  & https://huggingface.co/HuggingFaceM4/Idefics3-8B-Llama3 \\ 
Qwen2.5-VL-7B & https://openrouter.ai/qwen/qwen-2.5-vl-7b-instruct/api \\ 
llava-onevision-7b & https://huggingface.co/llava-hf/llava-onevision-qwen2-7b-ov-hf \\ 
Phi-4-multimodal  & https://openrouter.ai/microsoft/phi-4-multimodal-instruct/api \\ 
gemma-3-4b-it & https://openrouter.ai/google/gemma-3-4b-it/api \\ 
smolvlm-2b & https://huggingface.co/HuggingFaceTB/SmolVLM2-2.2B-Instruct \\ 

\bottomrule
\end{tabular}
\end{table}

\clearpage
\subsubsection{Negative Data Examples}
This section shows examples of diagram–question pairs removed for failing quality control with explanations.

\begin{figure}[!htbp]
    \centering
    \includegraphics[width=1\linewidth]{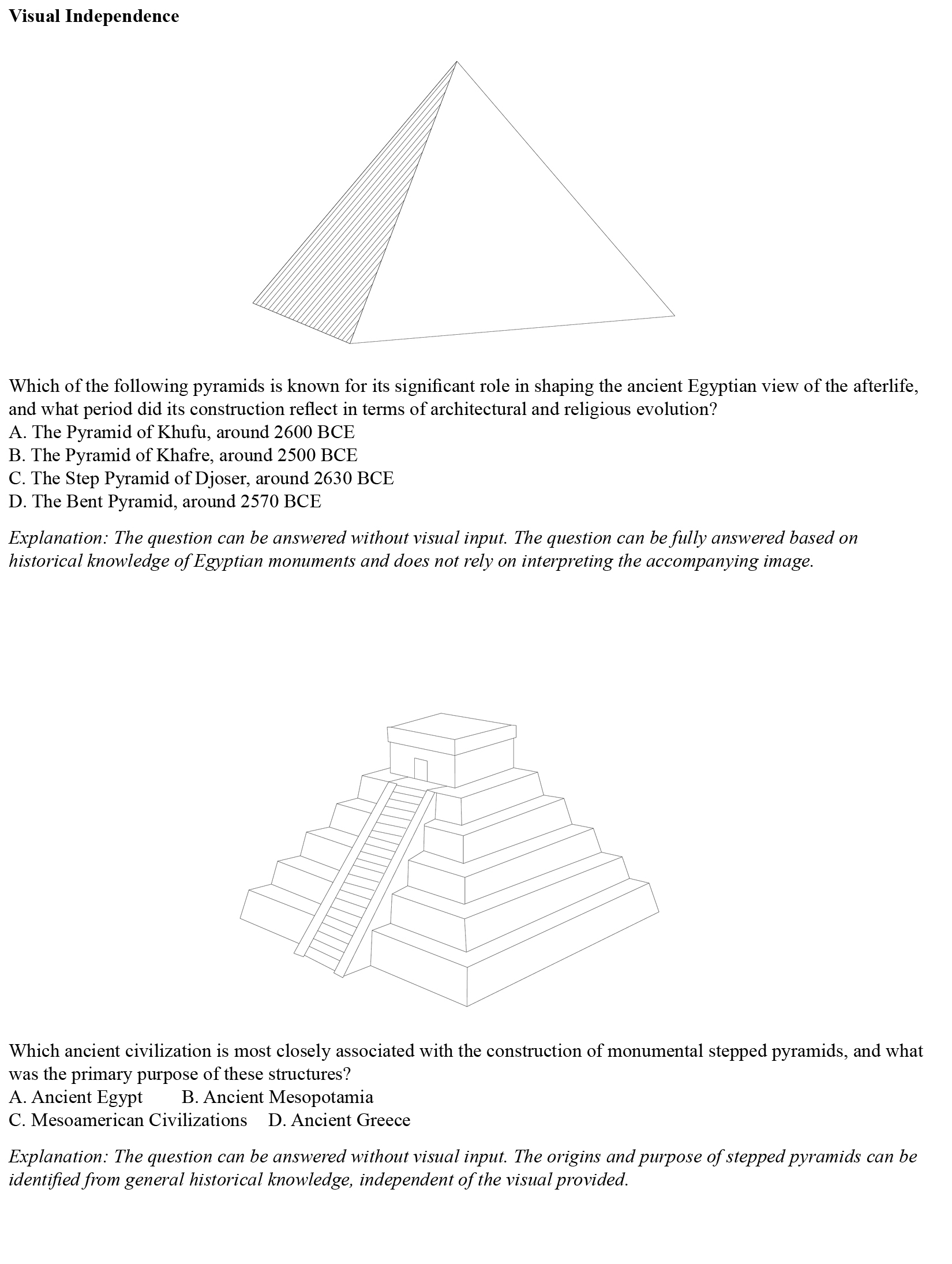}
    \caption{Examples of questions that do not require visual input to answer.}
\end{figure}

\newpage 
\begin{figure}[!htbp]
    \centering
    \includegraphics[width=1\linewidth]{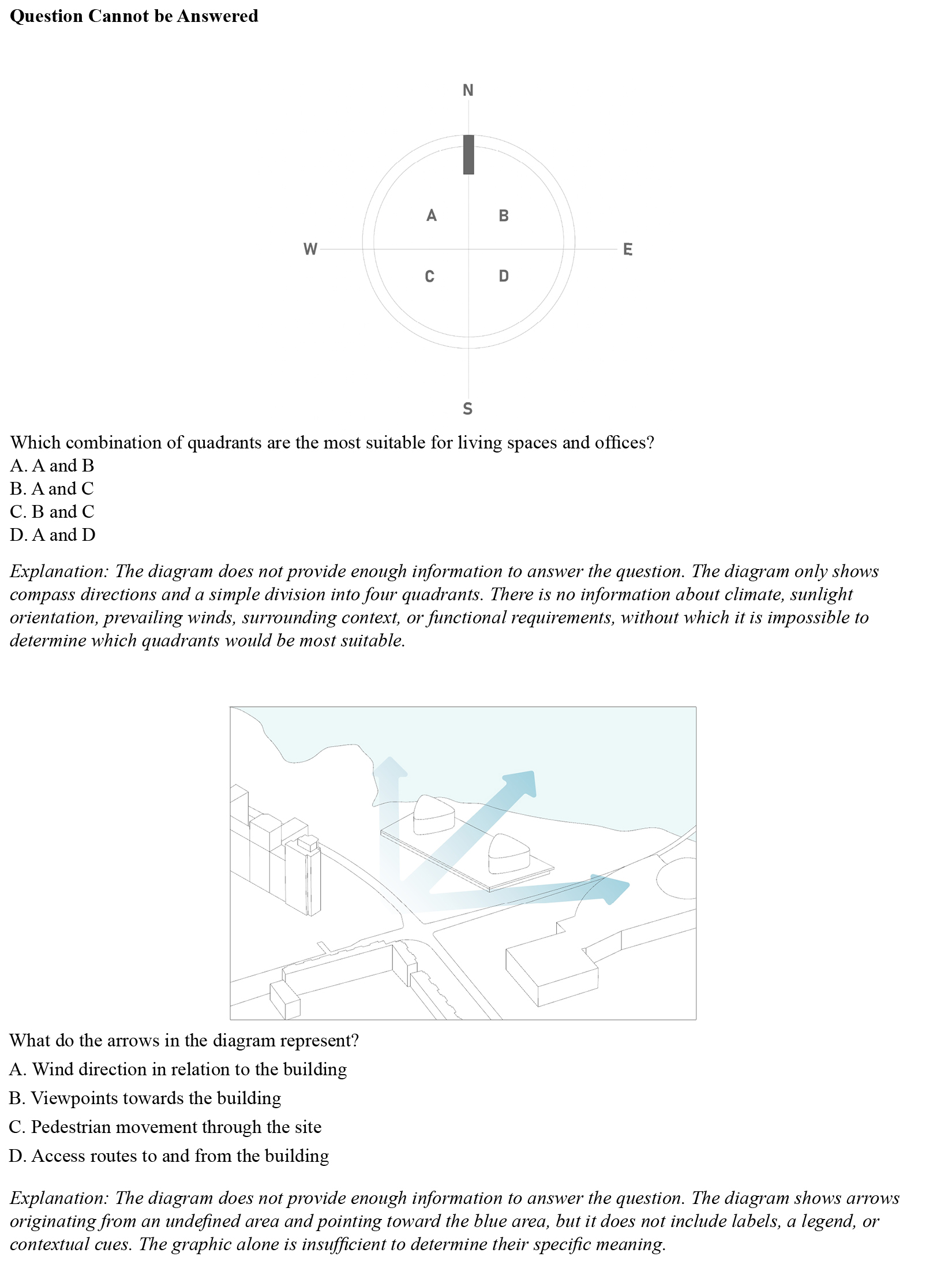}
    \caption{Examples of diagrams that do not provide sufficient information to answer the questions.}
\end{figure}

\newpage 
\begin{figure}[!htbp]
    \centering
    \includegraphics[width=1\linewidth]{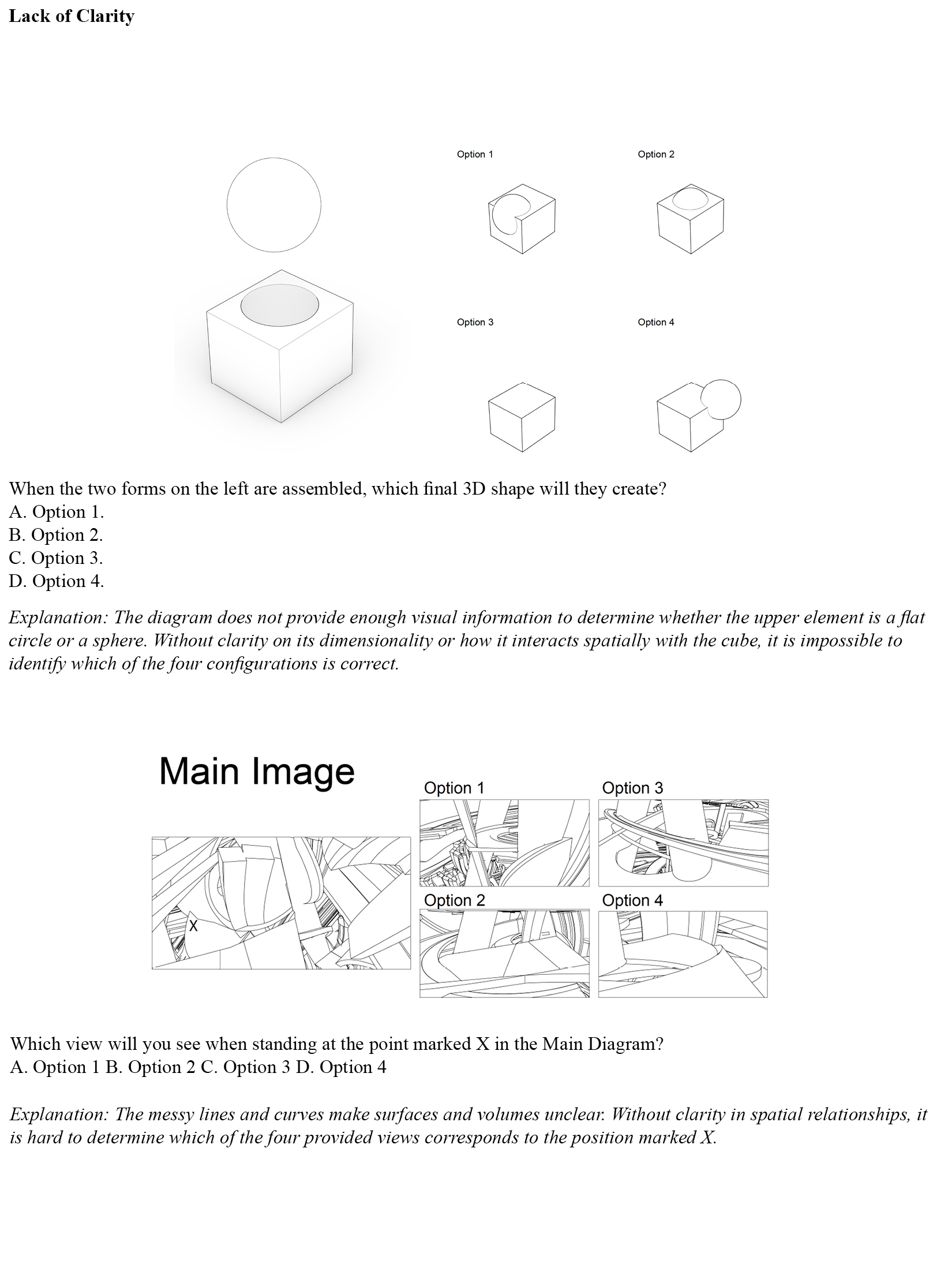}
    \caption{Examples of diagrams with insufficient visual clarity.}
\end{figure}

\newpage 
\subsubsection{Detailed Failure Case Analysis}
\label{diagnostic analysis}
This section further demonstrates some typical failure cases, explaining how the model failed and what maybe the reasons causing the failure in detail.  

\begin{figure}[!htbp]
    \centering
    \includegraphics[width=1\linewidth]{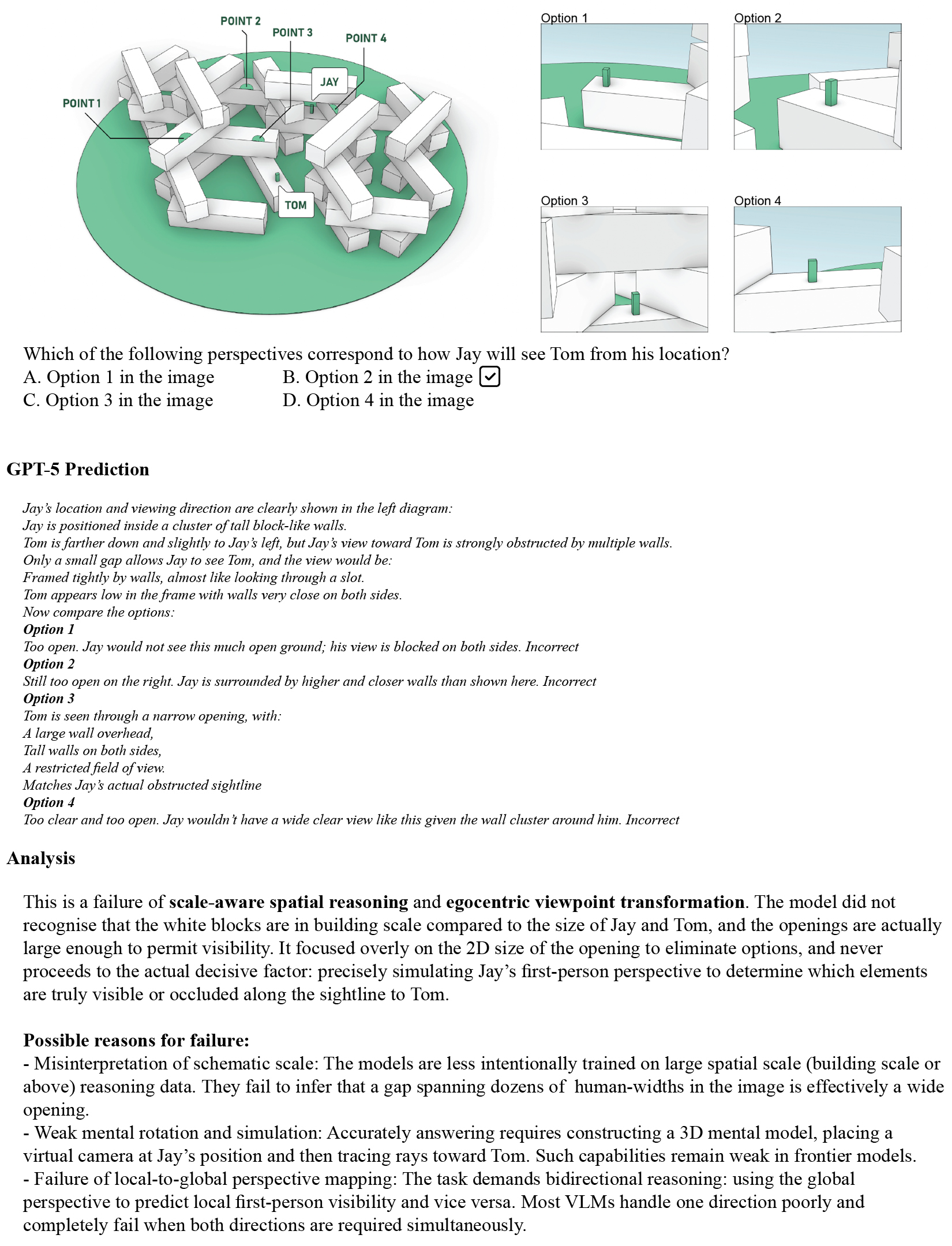}
    \caption{Failure Case 1 Analysis.}
\end{figure}

\newpage 
\begin{figure}[!htbp]
    \centering
    \includegraphics[width=1\linewidth]{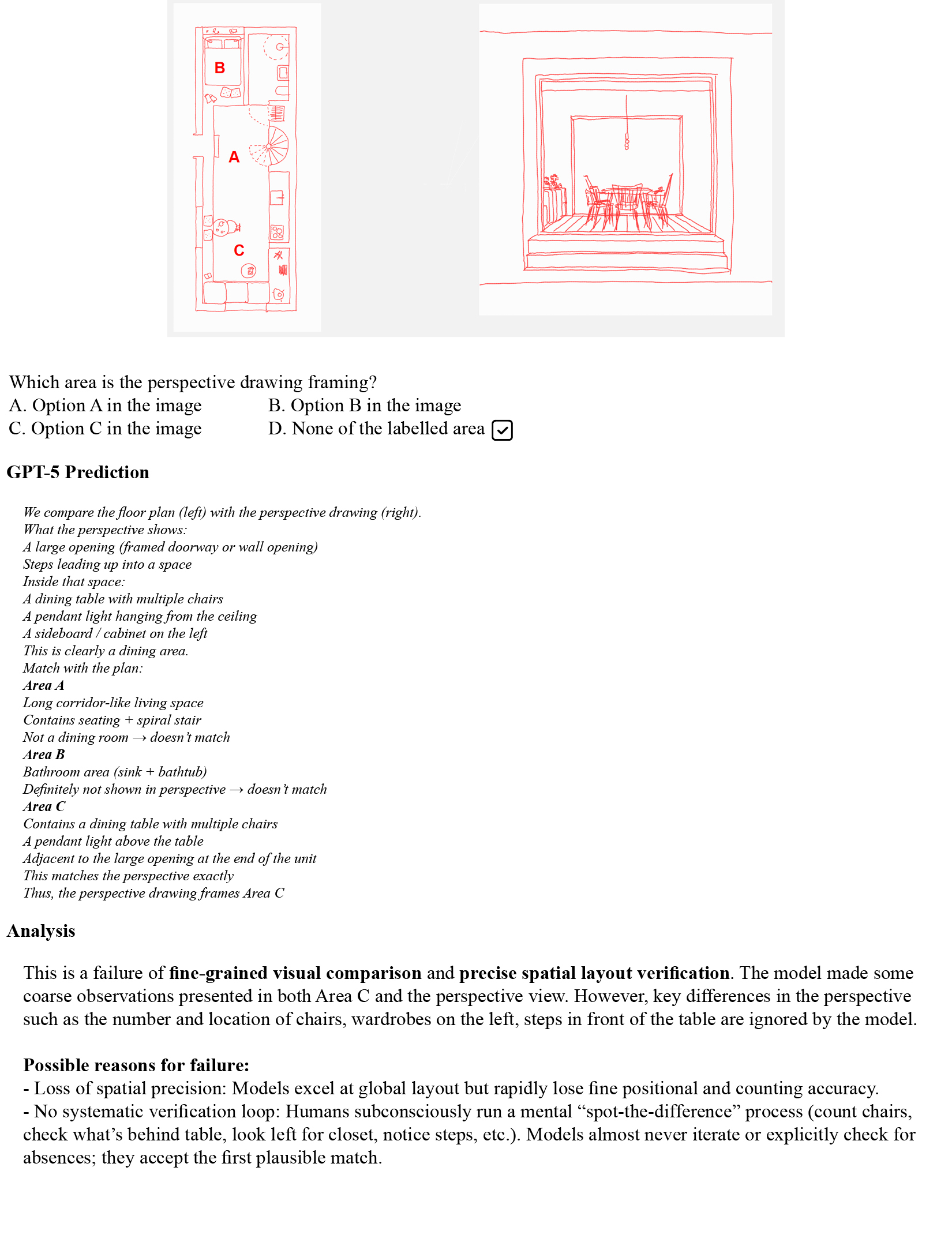}
    \caption{Failure Case 2 Analysis.}
\end{figure}

\newpage 
\begin{figure}[!htbp]
    \centering
    \includegraphics[width=1\linewidth]{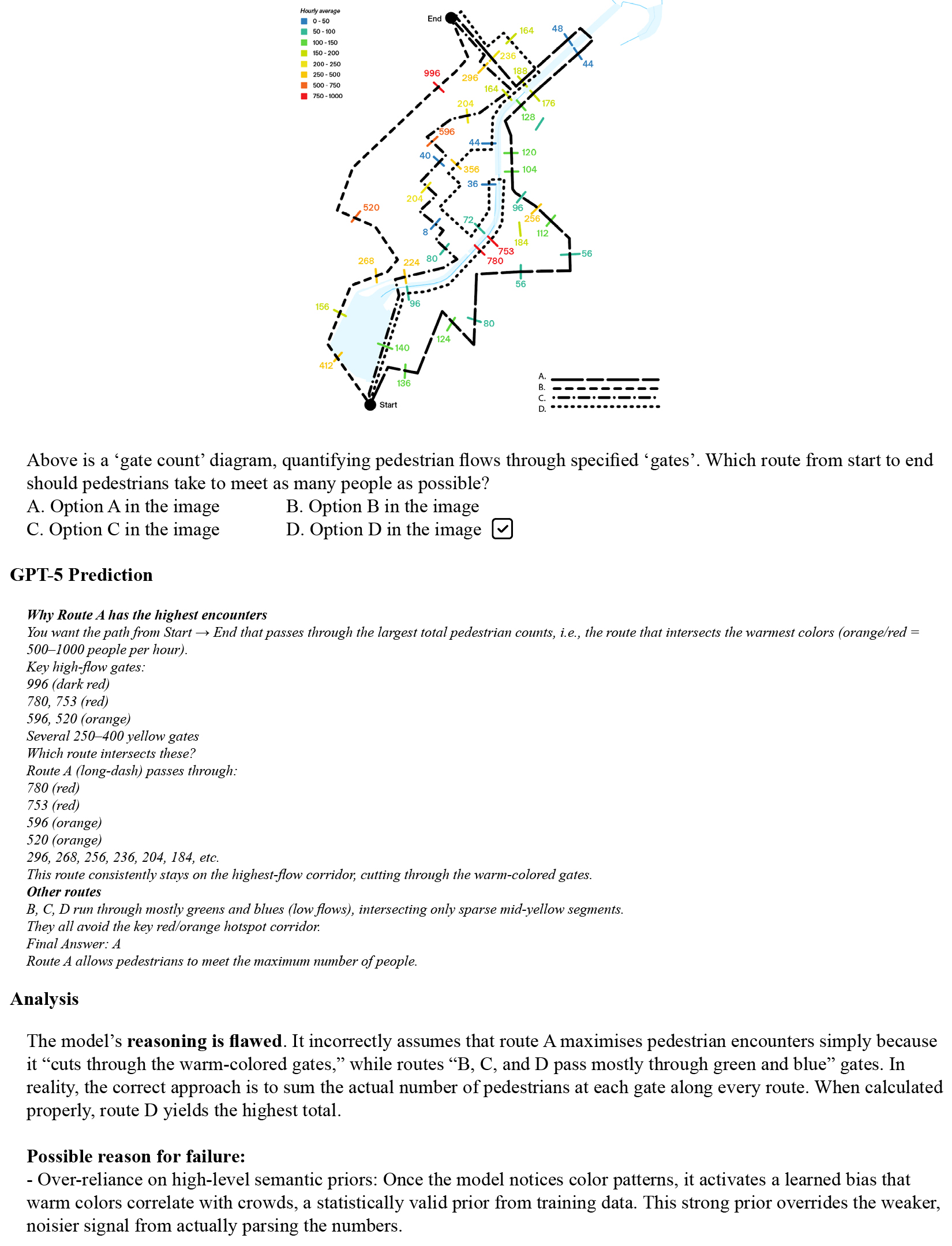}
    \caption{Failure Case 3 Analysis.}
\end{figure}
\newpage 
\begin{figure}[!htbp]
    \centering
    \includegraphics[width=1\linewidth]{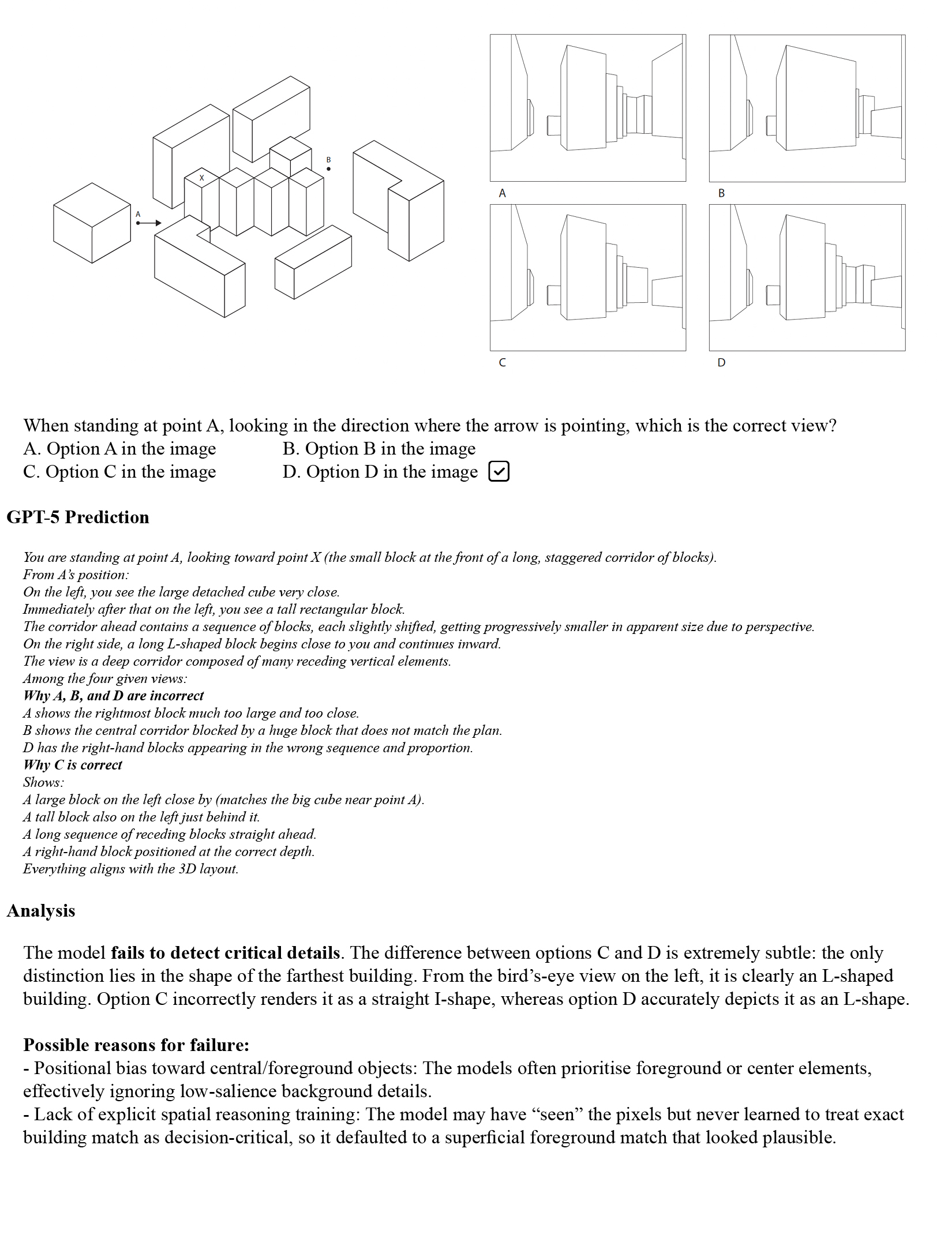}
    \caption{Failure Case 4 Analysis.}
\end{figure}
\newpage 
\begin{figure}[!htbp]
    \centering
    \includegraphics[width=1\linewidth]{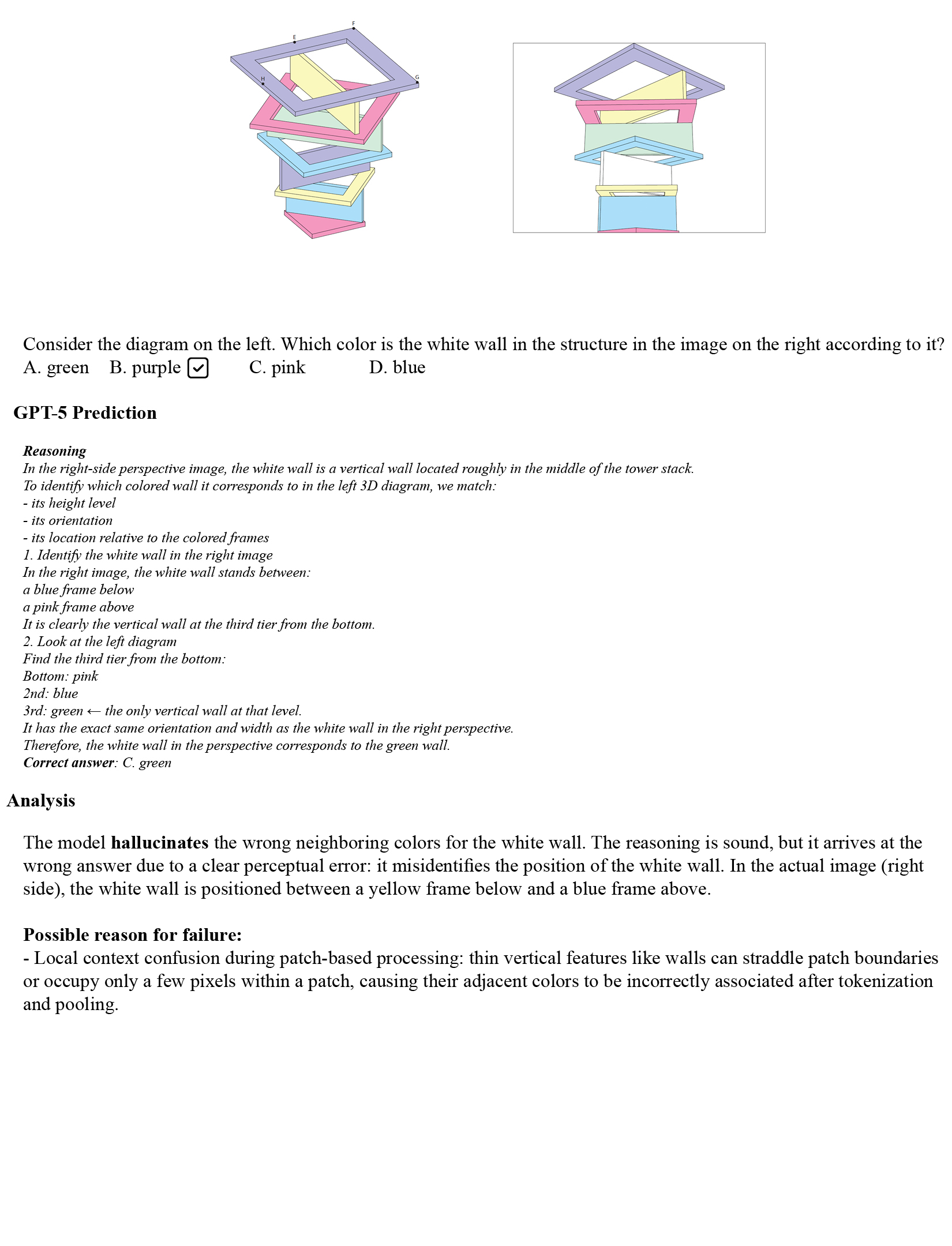}
    \caption{Failure Case 5 Analysis.}
\end{figure}
\end{document}